\documentclass[11pt,a4paper]{article}
\usepackage[T1]{fontenc}
\usepackage[utf8]{inputenc}
\usepackage{lmodern}
\usepackage{amsmath,amssymb,amsthm,mathtools}
\usepackage{microtype}
\usepackage[margin=25mm]{geometry}
\usepackage{booktabs}
\usepackage[round]{natbib}
\usepackage[colorlinks=true,allcolors=blue!50!black]{hyperref}
\usepackage{xcolor}
\allowdisplaybreaks
\newtheorem{theorem}{Theorem}
\newtheorem{proposition}[theorem]{Proposition}
\newtheorem{lemma}[theorem]{Lemma}
\newtheorem{corollary}[theorem]{Corollary}
\theoremstyle{remark}
\newtheorem{remark}[theorem]{Remark}
\newcommand{\E}{\mathbb E}
\renewcommand{\P}{\mathbb P}
\newcommand{\R}{\mathbb R}
\newcommand{\Var}{\operatorname{Var}}

\newcommand{\Bin}{\operatorname{Bin}}
\newcommand{\tr}{\operatorname{tr}}
\newcommand{\ind}[1]{\mathbf 1\{#1\}}
\newcommand{\one}{\mathbf 1}
\newcommand{\hb}{\bar h}
\newcommand{\eps}{\varepsilon}
\newcommand{\ip}[2]{\langle #1,#2\rangle}
\newcommand{\norm}[1]{\lVert #1\rVert}
\newcommand{\risk}{\mathcal R}
\newcommand{\Qq}{\mathbb Q}
\newcommand{\step}[1]{\medskip\noindent\textbf{#1}\ }
\title{Refit or Average?\\ Joint and Separate Ridge Fits on the Same Randomly Grown Trees}
\author{Nicolas Mahler\\[3pt]
\small Datapred SAS, 23 rue Mirabeau, 94300 Vincennes, France\\
\small Datapred SA, EPFL Innovation Park, B\^atiment A, 1015 Lausanne, Switzerland\\
\small \texttt{nicolas.mahler@datapred.com}}
\date{1 January 2027}
\begin{document}
\maketitle
\begin{abstract}
Take $K$ trees and all their nodes. One can fit the values of all nodes together, by a single ridge regression, or fit each tree on its own and average the $K$ predictions. The trees, the nodes, the weights and the data are the same. Only the fit differs. Averaging shrinks, so a fair comparison must let the average be rescaled. We compare the joint refit with the average $\hb$ after any affine correction $A+B\hb$. Penalties, weights, $A$ and $B$ are fixed before the draw. Trees are grown independently of the data, inputs and splits are uniform, and errors are averaged over the trees. When the signal is the sum of two linear effects and their product, an interaction, the mean squared error of $A+B\hb$ is at least of order $n^{-a^*}$, up to logarithms. This holds for all positive penalties, possibly different between trees, all convex weights and any number of trees. The exponent $a^*$ falls with the dimension, from $0.551$ for $d=2$ to $0.172$ for $d=10$. When $K$ is a multiple of $d$ and at least $(n+1)^{2/3}$, the joint refit with a suitable penalty has mean squared error at most of order $n^{-2/3}$, up to logarithms, in every fixed dimension. So no such correction gives the average the rate of the joint refit of the same trees. The same separation holds for averages of leaf means, at every leaf size. The reason is short: for large $n$, a tree ridge loses a larger share of the interaction than of the two linear effects on average, and one factor cannot restore both. For a linear signal alone, one factor can undo the expected shrinkage. The bounds are about rates. They promise no gain at a given sample size. In a paired experiment in dimension $5$, with a protocol fixed before the run and all tuning done on the data, the corrected average has a smaller mean error than the joint refit in $7$ of the $30$ combinations of signal, noise level and sample size, all at the higher noise level, and a larger one in the other $23$.
\end{abstract}
\section{Introduction}\label{sec:intro}

Take $K$ trees and fix all their nodes. There are two natural ways to fit a regression function with them. One can estimate the values of all nodes together, by a single ridge regression on all $K$ trees. We call this the \emph{joint refit}. Or one can fit each tree on its own and average the $K$ predictions. Averaging is what random forests do. Refitting is known in practice \citep{ren2015global,buschjager2021improving}. This note asks what the joint fit brings when everything else is the same: same trees, same nodes, same weights, same data.

\paragraph{The rescaling objection.} Averaging shrinks. A tree of leaf means replaces the signal by its mean on a cell, and the average of many such means is flatter than the signal. Averages of tree ridges are too flat as well. So a comparison with the raw average is not fair. A user who sees the shrinkage will regress the responses on the averaged prediction $\hb$ and use $A+B\hb$, with two fitted numbers $A$ and $B$. The option \texttt{corr.bias} of the R package \texttt{randomForest} fits such a line to the out-of-bag predictions \citep{liaw2002classification,breiman2022randomforest}. For a linear signal this simple repair can be enough: if axes and thresholds are uniform, averaging cell means at a given positive depth multiplies all linear effects by the same factor, in expectation over the trees, and one number undoes it (Section~\ref{sec:averaging}). A comparison that ignores the repair would prove little. We therefore compare the joint refit with $A+B\hb$, for all constants $A$ and $B$. An oracle that knows the regression function may choose them, but before the trees and the data are drawn. Numbers fitted on the data are not constants: they can react to the trees and to the sample at hand. Our theorems do not cover them, and Section~\ref{sec:scope} returns to this limit.

\paragraph{Main result, in words.} Consider trees grown independently of the data, uniform inputs and uniform splits, in dimension $d\ge2$. Let the regression function be of the form \eqref{eq:signal}: a constant plus two linear main effects and their interaction, the product of the two centred variables. All three effects are nonzero. Fit one ridge regression per tree and average the $K$ fits with any convex weights. Penalties and weights are fixed in advance. The mean squared error of $A+B\hb$ is then at least of order $n^{-a^*}$, up to logarithms, with an exponent $a^*$ that falls from $0.551$ for $d=2$ to $0.172$ for $d=10$ (Theorem~\ref{thm:main}). This lower bound holds for all positive penalties, which may differ between trees, and for any number of trees. When $K$ is a multiple of $d$ and at least $(n+1)^{2/3}$, the joint refit with a suitable penalty has mean squared error at most of order $n^{-2/3}$, up to logarithms, in every fixed dimension (Theorem~\ref{thm:joint}). So, for such $K$, no affine correction gives the average the rate of the joint refit of the same trees (Corollary~\ref{cor:corr}). The number of trees matters here: with one tree and the same penalty, the two fits coincide. All errors are averaged over the draw of the trees, and we claim no separation for each fixed set of trees. The same separation holds for averages of leaf means, at every leaf size (Theorem~\ref{thm:leafcorr} and Corollary~\ref{cor:corr}).

The reason is short. Take deep trees of a given depth, without noise. In expectation, averaging removes about twice as much of an interaction as of a linear main effect (Proposition~\ref{prop:losses}). For tree ridges we prove less, but at every penalty: once $n$ is large, the interaction loses a larger share than the two main effects do on average (Section~\ref{sec:outline}). A single factor $B$ cannot restore both. A joint fit sets the size of each effect separately.

\paragraph{What is not said.} The trees do not look at the responses, the inputs are uniform on the cube, and splits are uniform. We say nothing general about trees grown on the responses. Section~\ref{sec:scope} contains one short result on an idealised supervised tree, an example in another model, and a question that we leave aside. The bounds compare rates. They do not predict who wins at a given sample size, and our constants are not optimised. The paired experiment of Section~\ref{sec:numerics} has $30$ cells, one per signal, noise level and sample size. Its protocol was fixed before the reported run, and runs made earlier do not enter the results. The corrected average does better than the joint refit in $7$ cells, all at the higher of the two noise levels: the linear signal at the five sizes, and the signal with an interaction at the two smallest. The joint refit does better in the other $23$. We therefore promise no practical gain.

\paragraph{Relation to an earlier paper.} The dictionary of node indicators used here comes from \citet{mahler2026kernel}. That paper builds the representation. The present note compares two ways of fitting it, and can be read alone.

\paragraph{Organisation.} Section~\ref{sec:setting} defines the trees and the estimators. Section~\ref{sec:averaging} computes what averaging removes. Section~\ref{sec:joint} bounds the joint refit from above. Section~\ref{sec:nocorr} bounds the uncorrected averages from below, and Section~\ref{sec:corr} the corrected ones. Section~\ref{sec:scope} states the scope, Section~\ref{sec:related} discusses related work and Section~\ref{sec:numerics} describes the experiment. Long proofs are in the appendices.
\section{Setting}\label{sec:setting}

\paragraph{Data.} Let $d\ge2$. The observations $(x_i,y_i)$, $i=1,\dots,n$, $n\ge1$, are independent with the same law, $x_i\in[0,1]^d$, $\E[y_i\mid x_i]=f(x_i)$ and $\Var(y_i\mid x_i)=\sigma^2$ with $0<\sigma^2<\infty$, and $\E f(x_1)^2<\infty$. A new input $x$ has the law of $x_1$ and is independent of everything else. We write $N=n+1$ and $\xi_j=x_j-\frac12$. Expectations are over the data, the trees and $x$.

\paragraph{Trees.} We use $K$ infinite binary trees. They are independent of each other and of the data. The root of each tree is $[0,1]^d$. At each node an axis $j$ is chosen, and the side $[a,b]$ of the cell along $j$ is cut at $a+(b-a)U$. The left child holds the points with $x_j\le a+(b-a)U$ and the right child the others. The root of tree $t$ cuts axis $1+((t-1)\bmod d)$. When a statement needs balanced roots, it says that $K$ is a multiple of $d$.
\begin{itemize}
\item \emph{Uniform rule.} At every node other than a root, the axis is uniform on $\{1,\dots,d\}$. All proportions $U$ are uniform on $[0,1]$. The axes, the proportions and the trees are independent. What is independent is the proportion that places each threshold inside its cell. The thresholds themselves are not independent, because the cells are nested.
\item \emph{Blind rule.} The roots are as above, with independent uniform thresholds. Below the roots, axes and thresholds are chosen in any way that ignores the data, keeps the trees independent and gives an infinite tree.
\end{itemize}
Only Theorem~\ref{thm:joint} (a) and (b) use blind rules. A split sends almost no point to its threshold, so conventions on closed sides do not matter for uniform inputs.

\paragraph{Dictionary.} The depth of a node $v$ is $p(v)$, with depth $0$ at the root. Each node of depth $p\ge1$ gives one feature, the indicator of its cell, with weight
\[
\omega(v)=\omega_{p(v)},\qquad \omega_p=2^{-p}.
\]
Up to a constant factor, this is the path dictionary of \citet{mahler2026kernel} for node gains $2^{-p}$. There the weight of a node is the mean of its own gain and of its parent's gain, that is $\frac32\,2^{-p}$. The factor $\frac32$ only rescales the penalties: a fit with penalty $\lambda$ there is the fit with penalty $\frac23\lambda$ here. Roots are left out, because a free intercept already fits constants. Since $\sum_{p\ge1}\omega_p=1$, the features of one point in one tree have squared norm $1$.

\paragraph{Three estimators.} All penalties, weights, leaf sizes and correction constants below are fixed without looking at the data or at the trees.
\begin{itemize}
\item The \emph{joint refit} $\hat f$ with penalty $\tau>0$ minimises, over $b\in\R$ and square-summable $w$,
\begin{equation}\label{eq:joint}
\sum_{i=1}^n\Bigl(y_i-b-\sum_{t=1}^K\sum_{v}w_{t,v}\sqrt{\omega(v)/K}\;\ind{x_i\in v}\Bigr)^2+\tau\sum_{t,v}w_{t,v}^2 .
\end{equation}
The inner sum runs over the nodes of tree $t$ other than its root.
\item The \emph{average of tree ridges} is $\hb=\sum_{t=1}^K\pi_th_t$, with $\pi_t\ge0$ and $\sum_t\pi_t=1$. Here $h_t$ minimises, on the nodes of tree $t$ alone and with its own penalty $\lambda_t>0$,
\begin{equation}\label{eq:treeridge}
\sum_{i=1}^n\Bigl(y_i-b-\sum_{v}w_v\sqrt{\omega(v)}\;\ind{x_i\in v}\Bigr)^2+\lambda_t\sum_vw_v^2 .
\end{equation}
\item The \emph{average of leaf means} with leaf size $q\in\{1,\dots,n\}$ is $F_q$. In each tree, take the last cell on the path of $x$ that holds at least $q$ observations, and the mean of the responses in that cell. Then $F_q(x)$ is the mean of these $K$ numbers. For uniform inputs and the uniform rule this cell exists almost surely.
\end{itemize}
The first two estimators use the same trees, nodes, weights and data. Only the fit differs. An affine correction replaces $\hb$ by $A+B\hb$ with constants $A,B\in\R$. They must be constants: with $A=f(x)$ and $B=0$ every lower bound would be empty. All minimisers exist and are unique, and tree ridges have nonnegative weights (Lemma~\ref{lem:clip}).

\paragraph{Exponents.} We use
\begin{equation}\label{eq:exponents}
\alpha=2\bigl(1-\sqrt{1-1/d}\bigr),\quad a=\frac{2\alpha}{1+2\alpha},\qquad
\gamma=2\bigl(1+(d-1)\ln(1-1/d)\bigr),\quad a^*=\frac{2\gamma}{1+2\gamma},
\end{equation}
and $\Lambda_n=n(1+\ln n)^{d-1}$. Expanding the logarithm gives $\gamma=2\sum_{k\ge1}\frac{1}{k(k+1)d^k}$. Hence $\frac1d<\gamma<1$, and similarly $\frac1d<\alpha<1$. Also $\alpha\le\gamma$ (Lemma~\ref{lem:roots}). So
\[
\frac2{d+2}<a\le a^*<\frac23 .
\]
\begin{center}
\begin{tabular}{lcccc}
\toprule
$d$ & 2 & 3 & 5 & 10\\
\midrule
$a$ (leaf means) & 0.540 & 0.423 & 0.297 & 0.170\\
$a^*$ (tree ridges) & 0.551 & 0.431 & 0.301 & 0.172\\
$2/(d+2)$ & 0.500 & 0.400 & 0.286 & 0.167\\
\bottomrule
\end{tabular}
\end{center}
\section{What averaging does}\label{sec:averaging}

Before any noise or sampling, averaging has a simple effect. In expectation over the trees, it multiplies each effect by its own factor.

\begin{proposition}[What averaging removes]\label{prop:losses}
Let $x$ be uniform on $[0,1]^d$. Grow a tree by the uniform rule, with a uniform axis at every node, the root included, and stop it at depth $p\ge1$. For $\varphi\in L^2$, let $T_p\varphi(x)$ be the expectation, over the tree, of the mean of $\varphi$ on the final cell of $x$. For $i\ne j$,
\[
T_p\xi_j=(1-L_1)\,\xi_j,\qquad T_p(\xi_i\xi_j)=(1-L_{11})\,\xi_i\xi_j,\qquad T_p(\xi_j^2-\tfrac1{12})=(1-L_2)(\xi_j^2-\tfrac1{12}),
\]
with losses
\[
L_1=\Bigl(1-\frac1{2d}\Bigr)^p,\qquad L_{11}=2\Bigl(1-\frac1{2d}\Bigr)^p-\Bigl(1-\frac1d\Bigr)^p,\qquad L_2=3\Bigl(1-\frac1{2d}\Bigr)^p-2\Bigl(1-\frac2{3d}\Bigr)^p .
\]
\end{proposition}

The proof is in Appendix~\ref{app:prelim}. The three factors can be read from known results. \citet{arlot2014analysis} study the same splitting rule at a fixed depth. Their Corollary~11 gives the leading term of the squared bias for smooth functions. The exact moments in their Propositions~17 and~18 give the three factors after a short computation, although the paper does not present them as eigenvalues. For deep trees $L_{11}\approx2L_1$ and $L_2\approx3L_1$: an interaction loses about twice as much as a main effect, a curvature about three times as much.

\paragraph{Two variables.} Let $f=\mu+u_1\xi_1+u_2\xi_2+v\,\xi_1\xi_2$. Put $E_1=(u_1^2+u_2^2)/12$ and $E_{11}=v^2/144$, the variances of the two parts. Suppose that $E_1>0$. After averaging and the best affine correction, an elementary projection gives
\begin{equation}\label{eq:twovar}
\min_{A,B}\int(A+B\,T_pf-f)^2=\frac{E_1E_{11}\,(L_{11}-L_1)^2}{(1-L_1)^2E_1+(1-L_{11})^2E_{11}} .
\end{equation}
The denominator is positive, because $L_1<1$. Suppose now that both parts are present, so that $E_1E_{11}>0$. The difference $L_{11}-L_1=L_1-(1-1/d)^p$ is of the same order as $L_1$. So the corrected squared bias has the same order in $p$ as the raw one, $L_1^2E_1+L_{11}^2E_{11}$. The best $B$ is a compromise. It leaves the main effects too large or the interaction too small.

\paragraph{Why a linear target is too easy.} If $v=0$, the right side of \eqref{eq:twovar} is zero. With $A=(1-B)\mu$, the factor $B=1/(1-L_1)$ restores a linear signal exactly, at every depth $p\ge1$. A separation proved for linear signals and raw averages is therefore open to the rescaling objection. This is why Section~\ref{sec:nocorr}, on linear signals, is only a first step, and why Section~\ref{sec:corr} uses two main effects and their interaction.
\section{The joint refit}\label{sec:joint}

A ridge regression does at least as well as any comparator, at a price given by the norm of the comparator. We use this fact with a sharp constant.

\begin{lemma}[Price of a comparator]\label{lem:price}
Let $\Phi_1,\dots,\Phi_n$ be points of a Hilbert space, $\lambda>0$, and let $H$ be the smoother of the ridge regression with free intercept: $Hy=(\hat b+\ip{\hat w}{\Phi_i})_i$, where $(\hat b,\hat w)$ minimises $\sum_i(y_i-b-\ip w{\Phi_i})^2+\lambda\norm w^2$. For every $F\in\R^n$, $b\in\R$ and $w$,
\begin{equation}\label{eq:price}
\norm{(I-H)F}^2\le\sum_{i=1}^n\bigl(F_i-b-\ip w{\Phi_i}\bigr)^2+\frac\lambda2\norm w^2 .
\end{equation}
The constant $\frac12$ cannot be replaced by a smaller one.
\end{lemma}

\begin{proof}
The inequality holds because the difference of its two sides is a sum of two squares. Let $(\hat b,\hat w)$ be the fit to $F$, $r=(I-H)F$ its residual, and $u_i=b-\hat b+\ip{w-\hat w}{\Phi_i}$. The normal equations are $\sum_ir_i=0$ and $\sum_ir_i\Phi_i=\lambda\hat w$. So $\ip ru=\lambda\ip{\hat w}{w-\hat w}$. The residual of the comparator is $r-u$, hence
\[
\norm{r-u}^2+\frac\lambda2\norm w^2-\norm r^2
=\norm u^2-2\lambda\ip{\hat w}{w-\hat w}+\frac\lambda2\norm w^2
=\norm u^2+\frac\lambda2\norm{w-2\hat w}^2\ge0 .
\]
For the constant, fix the $\Phi_i$, not all equal, and choose $F$ with $\hat w\ne0$. Take $w=2\hat w$ and choose $b$ so that $\sum_iu_i=0$. The gap in \eqref{eq:price} is then $\norm u^2\le M\norm{\hat w}^2=\frac M4\norm w^2$, where $M=\sum_i\norm{\Phi_i}^2$. So any valid constant $c$ satisfies $c\ge\frac12-\frac M{4\lambda}$, and $\lambda\to\infty$ gives $c\ge\frac12$.
\end{proof}

For an integer $L\ge0$ let $|\ell|=\ell_1+\dots+\ell_d$ for $\ell\in\{0,1,2,\dots\}^d$, and
\[
M_L=\sum_{|\ell|\le L}\ \prod_{j=1}^d\max(1,2^{\ell_j-1}),\qquad \eta_L=\sum_{|\ell|>L}2^{-|\ell|}.
\]

\begin{theorem}[Joint refit]\label{thm:joint}
Let $K$ be a multiple of $d$ and $h=\frac1N+\frac2\tau<1$.
\begin{enumerate}
\item[(a)] Let $f(x)=\mu+\sum_jf_j(x_j)$ with $f_j$ absolutely continuous on $[0,1]$ and $V=\sum_j\int_0^1f_j'(s)^2ds<\infty$. For every law of $x$ and every blind rule,
\[
\E(\hat f(x)-f(x))^2\le(1-h)^{-2}\Bigl[\frac{dV}{4K}+\frac{\tau dV}{2N}+\frac{\sigma^2}N+\frac{\sigma^2}{4\tau}\Bigr].
\]
\item[(b)] If moreover $x$ has a density at most $\rho$, then for every integer $L\ge0$ the last two terms in the bracket can be replaced by
\[
\frac{\sigma^2}N\Bigl[M_L+\frac{\rho N}{4\tau}\,\eta_L\Bigl(2+\log_2^+\frac1{\eta_L}\Bigr)\Bigr],\qquad \log_2^+=\max(0,\log_2).
\]
\item[(c)] Let
\begin{equation}\label{eq:mixclass}
f(x)=\mu+\sum_{\emptyset\ne S\subset\{1,\dots,d\}}\int_{[0,1]^S}\psi_S(\theta)\prod_{j\in S}\ind{x_j>\theta_j}\,d\theta,\qquad V_{\rm mix}=\sum_S(2d)^{|S|}\norm{\psi_S}_2^2<\infty .
\end{equation}
Assume the uniform rule and a density of $x$ at most $\rho$. With $\tau=N^{1/3}$, $K\ge N^{2/3}$ and $N\ge64$,
\[
\E(\hat f(x)-f(x))^2\le C\,(V_{\rm mix}+\sigma^2)\,(1+\ln N)^d\,N^{-2/3},
\]
where $C$ depends only on $d$ and $\rho$.
\end{enumerate}
\end{theorem}

Part (a) needs no density and gives $N^{-1/2}$ for $\tau=\sqrt N$ and $K\ge\sqrt N$. In part (c) the set $S$ can contain all axes, and the power of $N$ does not depend on the dimension. The constant, the power of the logarithm and the weights in $V_{\rm mix}$ do. The rate $n^{-2/3}$ up to logarithms is not new. \citet{schuler2024highly} prove it, in probability and under conditions on the loss, for a ridge regression on all products of step functions placed at the observations. For uniform inputs their class of functions is essentially ours. \citet[Theorem~4.1]{mccartan2026seeing} prove it for a ridge regression on the leaves of random symmetric trees whose depth has a fixed law, with a density bounded from below and light-tailed noise. What we need, and prove here, is that the nodes of $K\ge N^{2/3}$ trees grown without the data are enough.

\paragraph{Idea of the proof.} The comparator uses few nodes. The two children of a root cut the space at one uniform threshold. Weighted by $f_j'$ at that threshold, they give an unbiased estimate of $f_j$, up to a constant, and the average over the roots has variance of order $1/K$. Its norm does not grow with $K$, and Lemma~\ref{lem:price} turns it into a bound on the bias. For the variance we do not count nodes. We project on a small space of step functions fixed in advance, a sparse grid, which is close to the indicator of every box. A leave-one-out identity then moves the bound from the observations to a new point. The proof is in Appendix~\ref{app:joint}.
\section{Averages without correction}\label{sec:nocorr}

From here on the inputs are uniform on $[0,1]^d$ and the trees follow the uniform rule. We start with linear signals and raw averages. These results are not enough to answer the question of this note, because of the rescaling objection. They fix the exponents and the tools.

\begin{theorem}[Leaf means, no correction]\label{thm:leaf}
Let $K$ be a multiple of $d$, $n\ge1$ and $1\le q\le n$.
\begin{enumerate}
\item[(a)] For every $f\in L^2$,
$\displaystyle \E(F_q(x)-f(x))^2\ge\frac49\,\frac{\sigma^2}{2^d\,q\,(1+\ln(n/q))^{d-1}}$.
\item[(b)] If $f(x)=\mu+\ip\beta x$, one can add $(1-\frac1d)^2e^{-2\alpha/q}(q/n)^{2\alpha}\Var f(x)$ to the right side.
\item[(c)] If $f(x)=\mu+\ip\beta x$ with $\beta\ne0$, then $\E(F_q(x)-f(x))^2\ge c_0\,\Lambda_n^{-a}$ for every $q$, where $c_0>0$ depends only on $d$, $\sigma^2$ and $\Var f(x)$.
\end{enumerate}
\end{theorem}

This is close to known results. \citet[Theorems~4 and~5]{klusowski2021sharp} proves bounds of the same form for a linear model, midpoint splits, a fixed depth and an infinite number of trees, with exponent $0.45$ in place of $a=0.54$ for $d=2$. \citet[Corollary~11]{arlot2014analysis} give the leading term of the squared bias, at fixed depth, for the present splitting rule. Part (a) makes explicit, in $q$ and $n$, the count of potential neighbours of \citet{lin2006random}. Theorem~\ref{thm:leaf} adds uniform thresholds, a stopping rule by leaf size, any number of trees and explicit constants.

The next result is about the per-tree ridge fits.

\begin{theorem}[Tree ridges, no correction]\label{thm:ridge}
Let $f(x)=\mu+\ip\beta x$ with $\beta\ne0$, and let $\pi_t=1/K$ for all $t$. There is $c_0>0$, depending only on $d$, $\sigma^2$ and $\beta$, such that for all $n\ge1$, all $K\ge1$ and all $\lambda\in(0,\infty)^K$,
\[
\E(\hb(x)-f(x))^2\ \ge\ c_0\,\Lambda_n^{-a^*}.
\]
\end{theorem}

\paragraph{Idea of the proof.} One tree with its data is an electrical network. The prediction at $x$ is a mean of the responses, weighted by the probability that a random walk from the cell of $x$ is absorbed at each observation. The walk stops near the depth where the penalty balances the number of observations, whatever $\lambda_t$ is. If the walk stops in small cells, few observations share the weight and the noise is large. If it stops in large cells, the mean is far from $f(x)$. Jensen's inequality along the path links the two, and this gives the exponent $\gamma$. The exponent is a lower bound. We do not claim that it is attained. The proof is in Appendix~\ref{app:network}.

\begin{corollary}[Same trees, linear signal]\label{cor:nocorr}
Let $f(x)=\mu+\ip\beta x$ with $\beta\ne0$ and $n\ge63$, let $K\ge N^{2/3}$ be a multiple of $d$, and let $\tau=N^{1/3}$. Then
\[
\frac{\min_{1\le q\le n}\E(F_q(x)-f(x))^2}{\E(\hat f(x)-f(x))^2}\ \ge\ \frac{c_1\,n^{2/3-a}}{(1+\ln n)^{d+(d-1)a}}\ \longrightarrow\ \infty .
\]
With $\hb$ as in Theorem~\ref{thm:ridge} and the infimum over $\lambda\in(0,\infty)^K$, the same holds with $a^*$ in place of $a$. For $d\ge3$, with $\tau=\sqrt N$ and $K\ge\sqrt N$ a multiple of $d$, the first ratio is at least $c_2\,n^{1/2-a}/(1+\ln n)^{(d-1)a}$. The constants $c_1,c_2>0$ depend only on $d$, $\sigma^2$ and $\beta$.
\end{corollary}

\begin{proof}
A linear function is of the form \eqref{eq:mixclass} with $\psi_{\{j\}}=\beta_j$, and the density of $x$ is $1$. Divide the lower bounds of Theorems~\ref{thm:leaf} (c) and~\ref{thm:ridge} by the upper bound of Theorem~\ref{thm:joint} (c). For the last claim, Theorem~\ref{thm:joint} (a) with $V=\norm\beta^2$ gives an upper bound of order $N^{-1/2}$, since $h\le\frac1{64}+\frac14<1$. One has $a<\frac12$ if and only if $\alpha<\frac12$, that is $d>16/7$.
\end{proof}
\section{Averages with correction}\label{sec:corr}

We now let the average be corrected by any constants $A$ and $B$. The signal has two main effects and their interaction:
\begin{equation}\label{eq:signal}
f(x)=\mu+u_1\xi_1+u_2\xi_2+v\,\xi_1\xi_2,\qquad u_1u_2v\ne0 .
\end{equation}

\subsection{A test function that no correction can move}\label{sec:test}

Let $m(x)=\E[\hb(x)\mid x]$ be the mean prediction. The corrected bias is $A+Bm-f$. Take a function $G$ with $\int G=0$ and $\int Gf=0$. Then
\begin{equation}\label{eq:testidea}
\int G\,(A+Bm-f)=B\int G\,m .
\end{equation}
The constants $A$ and $f$ disappear. If $\int Gm$ is not zero, the corrected bias is at least $|B|\,|\int Gm|/\norm G$. A small $B$ is allowed but does not help: the corrected average is then almost constant and misses most of $f$. So everything rests on one number, $\int Gm$. We use two such functions,
\begin{align}
G&=\frac{\xi_1(144\xi_2^2-6)}{u_1}+\frac{\xi_2(144\xi_1^2-6)}{u_2}-\frac{144\,\xi_1\xi_2}v,\label{eq:G}\\
G_*&=\frac{6\,\xi_1}{u_1}+\frac{6\,\xi_2}{u_2}-\frac{144\,\xi_1\xi_2}{v}.\label{eq:Gstar}
\end{align}
Both are orthogonal to $1$ and to $f$. The first suits leaf means, where a recursion gives a lower bound on $\int Gm$ in closed form. The second suits tree ridges. There $\int G_*m$ is the loss on the interaction minus the mean of the two losses on the main effects. The number $\int Gm$ plays the same role, but it is not a difference of losses.

\subsection{Leaf means}

\begin{theorem}[Leaf means, corrected]\label{thm:leafcorr}
Let $f$ be as in \eqref{eq:signal}.
\begin{enumerate}
\item[(a)] Consider one tree whose root axis is uniform. Let $1\le q\le n$, let $x'$ be uniform among the observations in the last cell on the path of $x$ that holds at least $q$ of them, $\xi_j'=x_j'-\frac12$ and $\Delta_j=\xi_j-\xi_j'$. Then
\begin{equation}\label{eq:closed}
\E\bigl[6\xi_1\Delta_1+6\xi_2\Delta_2-144\,\xi_1\xi_2\Delta_1\Delta_2\bigr]\ \ge\ \frac2{3d}\cdot\frac{(q+1)(n-q)(n-q+1)(n-q+2)(2n+9)}{n(n+1)(n+2)(n+3)(n+4)} .
\end{equation}
\item[(b)] Let $K$ be a multiple of $d$. There is $c_0>0$, depending only on $d,\sigma^2,u_1,u_2,v$, such that for all $n\ge1$, $1\le q\le n$ and $A,B\in\R$,
\[
\E(A+BF_q(x)-f(x))^2\ \ge\ c_0\,\Lambda_n^{-a}.
\]
\end{enumerate}
\end{theorem}

When $K$ is a multiple of $d$, the left side of \eqref{eq:closed} equals $\int Gm$ for $m(x)=\E[F_q(x)\mid x]$. The right side is positive for every $q<n$. For $q=n$ each prediction is the overall mean and both sides are zero. A correction can then lower the error a little, but it brings back no part of the variation of $f$. The proof is in Appendix~\ref{app:leaf}.

\subsection{Main result: tree ridges}

\begin{theorem}[Main result]\label{thm:main}
Let $f$ be as in \eqref{eq:signal}. There are $c_0>0$ and $n_0$, depending only on $d,\sigma^2,u_1,u_2$ and $v$, such that for all $n\ge n_0$, all $K\ge1$, all penalties $\lambda\in(0,\infty)^K$, all convex weights $\pi$ and all $A,B\in\R$,
\[
\E\bigl(A+B\,\hb(x)-f(x)\bigr)^2\ \ge\ c_0\,\bigl(n(1+\ln n)^{d-1}\bigr)^{-a^*}.
\]
\end{theorem}

The penalties may depend on $n$ and differ between trees, and they are fixed before the data and the trees are drawn. A penalty much larger than $n$ makes a tree ridge almost constant, and a large $B$ then rescales it. This is the most natural form of the rescaling objection, and the theorem covers it.

\begin{corollary}[Same trees, nodes, weights and data]\label{cor:corr}
Let $f$ be as in \eqref{eq:signal}, let $\tau=N^{1/3}$ and let $K\ge N^{2/3}$ be a multiple of $d$. There is $c>0$, depending only on $d,\sigma^2,u_1,u_2,v$, such that for $n\ge\max(n_0,63)$,
\[
\frac{\inf_{\lambda,\pi,A,B}\E(A+B\,\hb(x)-f(x))^2}{\E(\hat f(x)-f(x))^2}\ \ge\ \frac{c\,n^{2/3-a^*}}{(1+\ln n)^{d+(d-1)a^*}}\ \longrightarrow\ \infty .
\]
The same holds for $\inf_{q,A,B}\E(A+BF_q(x)-f(x))^2$, for $n\ge63$, with $a$ in place of $a^*$.
\end{corollary}

\begin{proof}
Since $x_1=\int_0^1\ind{x_1>\theta}d\theta$, the function \eqref{eq:signal} is of the form \eqref{eq:mixclass} with constant $\psi_{\{1,2\}}=v$, $\psi_{\{1\}}=u_1-\frac v2$ and $\psi_{\{2\}}=u_2-\frac v2$. Divide the lower bounds of Theorems~\ref{thm:main} and~\ref{thm:leafcorr} (b) by the upper bound of Theorem~\ref{thm:joint} (c) with $\rho=1$.
\end{proof}

\subsection{How the main proof goes}\label{sec:outline}

The full proof is in Appendix~\ref{app:main}. Here is its structure. Consider one tree, one penalty $\lambda$, and write $s=\lambda/n$.

\emph{Losses.} Let $e_j=\sqrt{12}\,\xi_j$ and $e_{12}=e_1e_2$, which are orthonormal. Let $d_i=1-\E[e_i(x)\,He_i(x)]$ for $i\in\{1,2,12\}$, where $Hg(x)$ is the prediction for noiseless responses $g(x_i)$. These are the shares of each effect that one tree ridge loses. Symmetry gives
\[
\int G_*\,m=\mathcal D:=d_{12}-\tfrac12(d_1+d_2).
\]
We must show that $\mathcal D>0$, with the right size, for every $s>0$ once $n$ is large. For $n=1$ the prediction does not depend on $x$, and $\mathcal D=0$.

\emph{Splitting along the tree.} Each of $e_1,e_2,e_{12}$ is a sum of steps, one per cut: the step at a node is the change in the cell mean when the node is cut. After averaging over the orientation of the cuts, the steps do not interact. Each loss becomes a sum over nodes of a weight times one minus the gain of the node, where the gain is the share of the step that the ridge keeps.

\emph{Small penalties, $s\le\delta$.} The losses $d_1,d_2$ are of exact order $n^{-\alpha}+s^\beta$ for some $\beta$ with $\beta(1+2\ln2)\le\gamma$. To compare $d_{12}$ with them, we freeze the first $M$ cuts and refit below. A step of the interaction carries the squared distance of its cell from the centre line of the other axis. Averaging over the order of the first cuts shows that this factor exceeds $3/5$, outside an event that does not matter. Since $\frac35>\frac12$, the contrast is positive and of the order of the losses.

\emph{Large penalties, $s\ge\delta$.} In an infinite sample we draw two random nodes, one distributed as the weights of the main effects and one as the weights of the interaction. We couple them so that the gain of the first is never below that of the second, and exceeds it by at least $c/s$ on an event of fixed probability. This gives $\mathcal D\ge c/s$. The passage to $n$ observations costs an error of order $1/(s\sqrt n)$, smaller by a factor $\sqrt n$, even when $s\to\infty$.

\emph{Assembly.} Put $h=\Lambda_n^{-1/(1+2\gamma)}$. Trees with very small $s$ put weight on close neighbours and pay in noise. Trees with moderate $s$ pay at least $h^\gamma$ in contrast. Trees with large $s$ keep a signal of order $1/s$ at most and pay a contrast of order $1/s$ at least. In all three cases, the cost is at least $h^\gamma$ times the signal that the average keeps. For a small error the factor $B$ must be at least of the order of the inverse of that signal. So the squared error is at least of order $h^{2\gamma}=\Lambda_n^{-a^*}$. All quantities are averages over trees with nonnegative weights, so different penalties can be mixed.
\section{Scope}\label{sec:scope}

\paragraph{Fixed corrections.} In Theorems~\ref{thm:leafcorr} and~\ref{thm:main}, $A$ and $B$ are constants. They may depend on $n$, on the penalties and on the unknown $f$, so an oracle can choose them. In practice $A$ and $B$ are fitted on the data. They are then random and depend on the trees and on the sample. The oracle above does not settle this case. It chooses before the draw, while a fitted slope can adapt to the draw. So our theorems are not lower bounds for a fitted correction.

\paragraph{Linear signals.} For trees grown without the data, we prove nothing against a corrected average when the signal is linear. By Proposition~\ref{prop:losses}, trees stopped at a fixed positive depth multiply all linear effects by one factor, in expectation, and one constant undoes it. We do not claim either that a correction restores the rate of the joint refit in that case. In the experiment of Section~\ref{sec:numerics}, with a linear signal, the corrected average has the smaller mean error at the five sizes when $\sigma=1$, and the larger one at the five sizes when $\sigma=0.3$.

\paragraph{Slope and curvature.} Proposition~\ref{prop:losses} suggests that a signal with a slope and a curvature, without interaction, is as hard to repair as \eqref{eq:signal}. We have no proof. Our test functions use the interaction.

\paragraph{Richer corrections.} We do not study nonlinear functions of $\hb$, a second ensemble fitted to the residuals, combinations of ensembles with signed weights, or one free coefficient per tree. The last one is already a small joint refit.

\paragraph{Fixed dimension, fixed signal.} The dimension and the signal do not change with $n$. The constants and $n_0$ depend on them. We say nothing uniform when $d$ grows, or when $u_1$, $u_2$ or $v$ tends to zero.

\paragraph{Other laws and other trees.} The lower bounds use uniform inputs on the whole cube and the uniform rule. They are not general statements about averages of trees that ignore the data. For uniform inputs, averages of Mondrian trees have no first-order bias at an interior point \citep{mourtada2020minimax,cattaneo2026inference}, so they can be fast on a linear signal there.

\paragraph{What the exponents say.} The exponents $a$ and $a^*$ exceed $2/(d+2)$, the exponent of the minimax rate over functions whose Lipschitz constant is at most a fixed number. So our bounds do not say that averages are slower than this rate. They say that averages are slower than the joint refit of the same trees in two cases: linear signals without correction, and signals of the form \eqref{eq:signal} with any constant correction. We do not know whether $a^*$ is attained. The constants are not optimised, the comparison is asymptotic, and it says nothing about the winner at a given $n$. In the experiment of Section~\ref{sec:numerics} the smaller mean error is that of the joint refit or that of the corrected average, depending on the signal, the noise level and the sample size.

\subsection{Trees grown on the responses}\label{sec:supervised}

Practical trees look at the responses. This note proves one thing about them, in an idealised model with an infinite sample.

\begin{proposition}[A boundary effect]\label{prop:supervised}
Let $x$ be uniform on $[0,1]^d$ and $f(x)=\mu+\sum_{j\le s}\beta_jx_j$ with $2\le s\le d$ and $\beta_j\ne0$. Each node draws one uniform proportion $p_j$ per axis, all independent, and keeps the cut with the largest population gain $p_j(1-p_j)\beta_j^2\ell_j^2/4$, where $\ell_j$ is the side of the cell on axis $j$. A cell is final as soon as its volume is at most $\kappa$. Let $g_\kappa(x)$ be the expectation, over the tree, of the mean of $f$ on the final cell of $x$. There are $c_0>0$ and $\kappa_0>0$, depending only on $s$ and $\beta$, such that for all $0<\kappa\le\kappa_0$ and all $A,B\in\R$,
\[
\int(A+Bg_\kappa-f)^2\ \ge\ c_0\,\kappa^{3/s}.
\]
\end{proposition}

This is a boundary effect, for a linear signal, an infinite sample and trees grown to a small cell volume. Boundary effects are known for averages of trees. \citet{arlot2014analysis} describe them for two models in dimension one, and \citet{mourtada2020minimax} call them a standard artifact. What the proposition adds is that here, after every affine correction, the faces leave a squared error of order at least $\kappa^{3/s}$ over the cube. It says nothing about the interior of the cube. The proof is in Appendix~\ref{app:supervised}.

\begin{remark}[Stumps]\label{rem:stumps}
The proposition is not a general fact about averages of trees for a linear signal. Take stumps: each tree has a single cut, at a uniform threshold, and the axis is cycled or uniform. If the cut is on axis $j$ at $\theta$, the mean of $x_j$ on the cell of $x$ is $\frac12(\theta+\ind{x_j>\theta})$, whose expectation over $\theta$ is $\frac12+\frac12\xi_j$. So the average of the stumps has expectation $\bar f+\frac1{2d}(f-\bar f)$ with $\bar f=\int f$, for a uniform axis or when the number of stumps is a multiple of $d$. With $B=2d$ and $A=(1-2d)\bar f$ the corrected expectation is exactly $f$. This is another model, since the axis does not depend on the signal and there is one cut whatever the volumes. We do not know whether the restriction to small $\kappa$ in Proposition~\ref{prop:supervised} is needed.
\end{remark}

\paragraph{A question left aside.} Let trees be grown on the responses, and let the signal have two main effects and their interaction. Is the affinely corrected average of the per-tree fits slower than the joint refit of the same trees? This note does not answer. Our proofs rest on symmetries that are lost once the cuts depend on the responses.
\section{Related work}\label{sec:related}

\paragraph{Refitting an ensemble.} \citet{ren2015global} refit all leaf values of a trained forest jointly, under a quadratic penalty. \citet{buschjager2021improving} refine leaf values by gradient descent. Both report gains, and neither proves a theorem on the refit. \citet{raymond2024joint} compare several ensembles with a joint refit of their leaf values, and \citet{feng2020tree} compare a forest with a ridge regression that uses the kernel of the forest. Both comparisons are experimental. \citet{balog2016mondrian} compare, for the leaves of Mondrian trees, the objective of a joint ridge regression with that of an average, and measure both on one data set with the same $50$ partitions. For one tree the two fits can coincide \citep[Appendix~B.1]{balog2015mondrian}. \citet{mccartan2026seeing} prove a rate for a joint ridge regression on the leaves of random symmetric trees. The law of the depth is fixed as $n$ grows, and the average of the same trees is not studied. \citet[Appendix~A]{devos2025compressing} show on an example that trees fitted one by one need not form an optimal ensemble. Their example has two trees with one cut each, the signal $y=x$ and no noise. For uniform inputs the two jumps of the average are equal, and those of the joint optimum are not. So no affine correction of the average reaches the optimum, a remark that is not in their paper. That separate and joint fits differ on the same partitions, even after a correction, can thus be seen on two cuts. Such examples have no rate.

Trees of a fixed depth do not settle the question either. Their raw average is not even consistent in general. But with one cut per tree the joint fit is additive, and it misses an interaction as well. The gap studied here is a difference in rates, at unlimited depth, with all penalties and all constant corrections allowed.

\paragraph{One ridge regression per tree.} The nodes of one tree can be used as features of a linear model. \citet{agarwal2022hierarchical} show that a ridge regression on the cuts of one tree shrinks each step along the path, and apply it tree by tree before averaging. The method RF+ of \citet{agarwal2023integrating} replaces each tree by a regularised generalised linear model on its cuts and on the raw variables, with a ridge penalty in the main experiments, and averages the models. This is the practical counterpart of our average $\hb$, for trees grown on the responses and with raw linear terms added.

\paragraph{Single model against ensemble.} \citet{ruben2025no} compare one ridge regression on $M$ random features with an average of $K$ ridge regressions on $M/K$ features each. With an optimal penalty, the single model has the smaller error. The proof uses deterministic equivalents under a Gaussian universality assumption. Their rates are mostly in the number of features. In the sample size they find one rate, the same for all $K$, when each model has many more features than there are observations. There is no correction of the average, and the features are not trees. They also recall that, as $K$ grows, averages of ridge fits on independent random projections reach the risk of the limiting kernel predictor. Nothing similar holds for our trees: for the signal \eqref{eq:signal}, the average stays slower than the joint refit, however large $K$ is (Corollary~\ref{cor:corr}). Averaging separate ridge fits is not always costly: when the \emph{data} are split and the kernel is shared, the average can keep the minimax rate \citep{zhang2015divide}. Here the data are shared and the dictionary is split.

\paragraph{Bounds for trees and their averages.} \citet{lin2006random} bound the error of such averages from below through the number of potential neighbours, for a fixed leaf size. \citet{arlot2014analysis} compute the bias of several models. Their balanced model has the splitting rule used here, at a fixed depth. \citet{klusowski2021sharp} proves upper and lower bounds for a linear model and midpoint splits. \citet{mourtada2020minimax} prove minimax rates for Mondrian trees and their averages over classes of H\"older functions. For functions with a Lipschitz gradient, this is for averages of many trees, away from the faces of the cube. \citet{tan2022cautionary} prove a lower bound for a single honest tree with cells of mass at least $1/n$, on additive signals with continuously differentiable components. Their simulations suggest that it does not hold for averages. \citet{chetverikov2026inconsistency} study trees grown on the responses, by the CART criterion on bootstrap samples, for one scalar input. They show that their average is inconsistent when the node size is fixed. \citet{dagdoug2025rkhs} show that an infinite forest minimises a penalised criterion in its own reproducing kernel space. That criterion is not a ridge regression, and the paper contains no rate and no comparison with a refit.

\paragraph{Correcting the bias of averages.} The option \texttt{corr.bias} of \texttt{randomForest} regresses the responses on the out-of-bag predictions. The manual calls it experimental \citep{breiman2022randomforest}. It has the affine form studied here, but its two coefficients are fitted, so our theorems do not cover it. \citet{chen2022debias} compare it in experiments with smoothers, second forests and other methods. They find that corrections help except on very noisy data, that a second forest does best in general, and that this default option often works poorly. \citet{ghosal2021boosting} fit a second forest to the residuals. \citet{aytug2026attenuated} uses an affine correction in practice for causal forests that average leaf effects, after finding slopes well below one in simulations. \citet{cattaneo2026inference} remove bias terms by combining ensembles of Mondrian trees of different sizes with signed weights fixed in advance. These works do not contain a lower bound on what an affine correction can achieve.

\paragraph{Rates of the joint refit.} The rate $n^{-2/3}$ up to logarithms for functions with square-integrable mixed derivatives is that of \citet{schuler2024highly}. We claim no new rate, only that nodes of trees grown without the data reach it.

\paragraph{Search.} We searched for prior results on 28 December 2026, with queries on joint refits against averages on the same trees, on lower bounds for bias-corrected averages of trees, and on affine recalibration of random partitions. We found no comparison of the two fits on the same trees in terms of rates, and no lower bound that survives an affine correction. We may have missed work under other names.
\section{Numerical illustration}\label{sec:numerics}

This section reports a paired experiment. Its protocol was fixed before the run and was not changed afterwards. The theorems compare rates, and only an experiment can show who wins at a given size.

\paragraph{Trees.} Dimension $d=5$, uniform inputs, uniform rule with cycled root axes, $K=500$ trees. Each tree was grown until it separated all the points in use, the $n$ observations and the test inputs. The cuts were drawn once and served all arms, all folds and all test inputs. Cuts that separate no points count in the depths. A node that holds a single point was not cut further. If this point was an observation used in the fit, the infinite path below the node was replaced by its equivalent resistance (Appendix~\ref{app:network}), so no depth was truncated. For the joint refit, the scalar product of two distinct points in one tree is $1-2^{-r}$, where $r$ is the depth of their last common cell. When a fold was left out, the cuts did not change. In a tree ridge, a node without training observations takes the value of its parent.

\paragraph{Signals.} Three signals, each with $\Var f(x)=1$. In the last two, the second part has $20\%$ of the variance.
\begin{enumerate}
\item[(L)] linear: $f=\sqrt6\,(\xi_1+\xi_2)$;
\item[(I)] two main effects and their interaction: $f=\sqrt{4.8}\,(\xi_1+\xi_2)+\sqrt{28.8}\,\xi_1\xi_2$;
\item[(C)] slope and curvature: $f=\sqrt{4.8}\,(\xi_1+\xi_2)+\sqrt{18}\,(\xi_1^2+\xi_2^2-\frac16)$.
\end{enumerate}
Signal (L) was included because the correction should help most there. For penalties fixed in advance, Theorem~\ref{thm:joint} covers the joint refit for the three signals. Our lower bounds with a correction cover signal (I) only, for fixed penalties and constant corrections. No theorem of this paper covers a procedure tuned on the data, so the experiment illustrates the theorems and does not test them.

\paragraph{Noise and sizes.} Gaussian noise with $\sigma\in\{0.3,1\}$, and $n\in\{128,384,1152,3456,10368\}$. All sizes satisfy $K\ge N^{2/3}$. We do not know $n_0$, so nothing says that these sizes are in the range of Theorem~\ref{thm:main}.

\paragraph{Four arms, on the same trees and data.}
\begin{enumerate}
\item Joint refit $\hat f$, with $\tau$ chosen by cross-validation.
\item Average of tree ridges $\hb$ with equal weights and one common penalty, chosen by cross-validation of the average.
\item Corrected average of tree ridges, with equal weights, one common penalty and a fitted correction. The penalty was chosen by the corrected cross-validation error, separately from arm 2.
\item Corrected leaf means, with $q$ and the correction chosen in the same way.
\end{enumerate}

\paragraph{The fitted correction.} Let $\hat m$ be $\hb$ or $F_q$, and let $\bar y$ be the mean of the responses used to fit it. Arms 3 and 4 predicted $\bar y+\hat A+\hat B(\hat m-\bar y)$, which has the affine form $A+B\hat m$. For each penalty or leaf size, $\hat A$ and $\hat B$ came from one least-squares regression over the $n$ observations. The response was $y_i$ minus the mean of the training responses when the fold of $i$ is left out. The regressor was the out-of-fold prediction at $x_i$ minus the same mean. The corrected cross-validation error was the mean squared residual of this regression. The same responses fitted the correction and scored it, so this error is a little optimistic. It only served to choose, and the errors reported below were measured on new inputs. The centring is needed. When the cell is the whole training set, uncentred predictions differ only from fold to fold, and the regression would fit the fold means. A very large penalty has the same problem. If the regressor is constant, the slope is not determined and we took $\hat B=0$. This includes the case where the cell is the whole training set. We called the regressor constant when its standard deviation was at most $10^{-6}$ times its largest absolute value. This test is relative, because at a large penalty a useful regressor is small. The regressor was computed from centred responses, not as a difference of two predictions.

\paragraph{Tuning.} All arms used the same five folds. They formed a uniformly random partition of the observations into five parts whose sizes differed by at most one, drawn independently of everything else. Cross-validation errors were means over the $n$ observations. Each arm had its own grid and made its own choice.

A penalty is the value used with all $n$ observations, in \eqref{eq:joint} or \eqref{eq:treeridge}, with sums over the observations. When a fold was left out and $m$ observations remained, the penalty was multiplied by $m/n$, so the penalty per observation did not change. This matters for a fitted correction. At a large penalty $\lambda$ the centred prediction is close to a multiple of $m/\lambda$. With the same $\lambda$ in the folds and at the end, the slope fitted in the folds would be too large by a factor $n/m$, about $5/4$. The rule was the same for the three ridge arms. Leaf sizes followed it too: a size $q$ in the folds became $\lfloor5q/4+1/2\rfloor$ on all the data, and the whole training set became $q=n$.

Penalties ran over $\frac13\,2^{-9},\frac13\,2^{-8},\dots,\frac13\,2^{21}$. In the code the weights carry an extra factor $\frac32$, and there the same penalties are $2^{-10},2^{-9},\dots,2^{20}$. Leaf sizes ran over the powers of $2$ smaller than the smallest training set, together with the whole training set. An arm took the largest candidate whose cross-validation error was at most $1+10^{-6}$ times the smallest error on its grid. If a chosen penalty was an end of the grid, ten more values were added on that side, still by factors of $2$, with the same data, trees and folds, and the choice was made again on the whole grid. This was done at most once on each side. An end that was still chosen was then kept, and the number of such cases is reported. All choices were made before any test error was computed.

\paragraph{Truncation.} Let $I$ be the interval with the same centre as the range of the $n$ responses and three times its length. In every arm the final prediction was replaced by the nearest point of $I$. The reason is that a fitted slope has no bound. Without a truncation we cannot show that the squared error of arm 3 has a finite second moment. With it all moments are finite, and the interval below has a meaning. The truncation was applied after all choices. It cannot raise the error at a point where $f(x)$ lies in $I$. The number of truncated predictions is reported for each arm.

\paragraph{Repetitions.} There were $200$ repetitions per cell. A repetition redrew the inputs, the noise, the trees, the folds and the test inputs. At a given size, the six pairs of a signal and a noise level used the same draws, the noise being $\sigma$ times the same standard normal variables. The relative residual of a linear system is the Euclidean norm of its residual divided by that of its right side. If it exceeded $10^{-10}$, the system was solved again more accurately with the same draws. No repetition was dropped.

\begin{table}[p]
\centering
\caption{Mean error of arms 2, 3 and 4 divided by the mean error of the joint refit, arm 1, over $200$ repetitions in each cell. A cell is a signal, a noise level $\sigma$ and a sample size $n$. The signals are (L) linear, (I) two linear main effects and their interaction, and (C) slope and curvature. The row ``average'' is arm 2, the average of tree ridges without correction. The row ``corrected'' is arm 3, the average of tree ridges with a fitted affine correction, and is the primary quantity. The row ``leaf means'' is arm 4, the average of leaf means with a fitted affine correction. Brackets give approximate $95\%$ intervals, which hold cell by cell and not jointly. A ratio below $1$ means that the arm has a smaller mean error than the joint refit.}\label{tab:protocol}
\par\medskip\small
\begin{tabular}{llccccc}
\toprule
Signal, $\sigma$ & Arm & $n=128$ & $384$ & $1152$ & $3456$ & $10368$\\
\midrule
(L), $0.3$ & average & 7.305 & 9.964 & 12.987 & 16.210 & 20.754\\
 & & {\scriptsize[7.083, 7.533]} & {\scriptsize[9.758, 10.175]} & {\scriptsize[12.764, 13.213]} & {\scriptsize[15.974, 16.449]} & {\scriptsize[20.511, 21.000]}\\[2pt]
 & corrected & 1.389 & 1.241 & 1.188 & 1.255 & 1.446\\
 & & {\scriptsize[1.324, 1.457]} & {\scriptsize[1.200, 1.285]} & {\scriptsize[1.159, 1.218]} & {\scriptsize[1.232, 1.279]} & {\scriptsize[1.426, 1.466]}\\[2pt]
 & leaf means & 1.929 & 1.921 & 2.033 & 2.266 & 2.717\\
 & & {\scriptsize[1.857, 2.004]} & {\scriptsize[1.872, 1.971]} & {\scriptsize[1.997, 2.071]} & {\scriptsize[2.230, 2.302]} & {\scriptsize[2.686, 2.748]}\\
\midrule
(L), $1$ & average & 2.058 & 2.958 & 4.070 & 5.661 & 7.785\\
 & & {\scriptsize[1.965, 2.155]} & {\scriptsize[2.886, 3.032]} & {\scriptsize[3.975, 4.167]} & {\scriptsize[5.547, 5.777]} & {\scriptsize[7.660, 7.913]}\\[2pt]
 & corrected & 0.822 & 0.694 & 0.628 & 0.660 & 0.726\\
 & & {\scriptsize[0.782, 0.864]} & {\scriptsize[0.667, 0.723]} & {\scriptsize[0.606, 0.652]} & {\scriptsize[0.644, 0.676]} & {\scriptsize[0.712, 0.740]}\\[2pt]
 & leaf means & 1.032 & 0.973 & 1.009 & 1.164 & 1.397\\
 & & {\scriptsize[0.982, 1.084]} & {\scriptsize[0.941, 1.007]} & {\scriptsize[0.978, 1.040]} & {\scriptsize[1.139, 1.189]} & {\scriptsize[1.375, 1.420]}\\
\midrule
(I), $0.3$ & average & 3.331 & 5.240 & 7.463 & 9.678 & 12.716\\
 & & {\scriptsize[3.265, 3.399]} & {\scriptsize[5.152, 5.329]} & {\scriptsize[7.360, 7.566]} & {\scriptsize[9.576, 9.780]} & {\scriptsize[12.593, 12.840]}\\[2pt]
 & corrected & 1.491 & 1.895 & 2.354 & 2.798 & 3.373\\
 & & {\scriptsize[1.462, 1.521]} & {\scriptsize[1.867, 1.922]} & {\scriptsize[2.326, 2.382]} & {\scriptsize[2.772, 2.825]} & {\scriptsize[3.342, 3.403]}\\[2pt]
 & leaf means & 1.524 & 1.920 & 2.392 & 2.858 & 3.524\\
 & & {\scriptsize[1.493, 1.556]} & {\scriptsize[1.892, 1.947]} & {\scriptsize[2.363, 2.420]} & {\scriptsize[2.832, 2.885]} & {\scriptsize[3.494, 3.554]}\\
\midrule
(I), $1$ & average & 1.335 & 1.769 & 2.377 & 3.083 & 4.369\\
 & & {\scriptsize[1.302, 1.369]} & {\scriptsize[1.738, 1.802]} & {\scriptsize[2.338, 2.416]} & {\scriptsize[3.045, 3.123]} & {\scriptsize[4.313, 4.425]}\\[2pt]
 & corrected & 0.921 & 0.937 & 1.076 & 1.265 & 1.614\\
 & & {\scriptsize[0.901, 0.942]} & {\scriptsize[0.923, 0.950]} & {\scriptsize[1.063, 1.089]} & {\scriptsize[1.253, 1.278]} & {\scriptsize[1.597, 1.632]}\\[2pt]
 & leaf means & 0.995 & 1.027 & 1.188 & 1.416 & 1.850\\
 & & {\scriptsize[0.970, 1.020]} & {\scriptsize[1.011, 1.044]} & {\scriptsize[1.174, 1.201]} & {\scriptsize[1.401, 1.430]} & {\scriptsize[1.831, 1.870]}\\
\midrule
(C), $0.3$ & average & 6.633 & 9.904 & 13.941 & 18.028 & 22.600\\
 & & {\scriptsize[6.443, 6.829]} & {\scriptsize[9.715, 10.096]} & {\scriptsize[13.698, 14.188]} & {\scriptsize[17.773, 18.287]} & {\scriptsize[22.310, 22.894]}\\[2pt]
 & corrected & 2.452 & 2.968 & 3.845 & 4.786 & 5.767\\
 & & {\scriptsize[2.377, 2.530]} & {\scriptsize[2.897, 3.041]} & {\scriptsize[3.775, 3.917]} & {\scriptsize[4.712, 4.861]} & {\scriptsize[5.690, 5.844]}\\[2pt]
 & leaf means & 2.684 & 3.236 & 4.156 & 5.174 & 6.276\\
 & & {\scriptsize[2.611, 2.759]} & {\scriptsize[3.164, 3.310]} & {\scriptsize[4.082, 4.230]} & {\scriptsize[5.097, 5.253]} & {\scriptsize[6.196, 6.358]}\\
\midrule
(C), $1$ & average & 1.977 & 2.953 & 4.171 & 5.622 & 7.590\\
 & & {\scriptsize[1.905, 2.053]} & {\scriptsize[2.884, 3.024]} & {\scriptsize[4.083, 4.261]} & {\scriptsize[5.526, 5.720]} & {\scriptsize[7.469, 7.712]}\\[2pt]
 & corrected & 1.153 & 1.273 & 1.593 & 2.030 & 2.580\\
 & & {\scriptsize[1.113, 1.194]} & {\scriptsize[1.238, 1.308]} & {\scriptsize[1.558, 1.629]} & {\scriptsize[1.993, 2.068]} & {\scriptsize[2.534, 2.626]}\\[2pt]
 & leaf means & 1.271 & 1.425 & 1.774 & 2.219 & 2.801\\
 & & {\scriptsize[1.223, 1.321]} & {\scriptsize[1.388, 1.463]} & {\scriptsize[1.735, 1.814]} & {\scriptsize[2.181, 2.258]} & {\scriptsize[2.754, 2.849]}\\
\bottomrule
\end{tabular}
\end{table}
\begin{table}[p]
\centering
\caption{Secondary results over $200$ repetitions in each cell. A cell is a signal, a noise level $\sigma$ and a sample size $n$. The signals are (L) linear, (I) two linear main effects and their interaction, and (C) slope and curvature. Arm 1 is the joint refit, arm 2 the average of tree ridges without correction, arm 3 the average of tree ridges with a fitted affine correction, and arm 4 the average of leaf means with a fitted affine correction. The columns under ``Geometric mean'' give the geometric mean, over the repetitions, of the error of arm 2 (average), arm 3 (corrected) or arm 4 (leaf means) divided by the error of arm 1. ``Share'' is the largest share of one repetition in the mean error of arm 3. ``Change'' is the largest absolute change, when one repetition is left out, of the mean error of arm 3 divided by that of arm 1. ``Ends kept'' is the number of repetitions, out of $200$, where the penalty kept is an end of the extended grid, for arms 1, 2 and 3.}\label{tab:secondary}
\par\medskip\small
\begin{tabular}{lrcccccc}
\toprule
 & & \multicolumn{3}{c}{Geometric mean} & \multicolumn{2}{c}{Arm 3} & \\
\cmidrule(lr){3-5}\cmidrule(lr){6-7}
Signal, $\sigma$ & $n$ & average & corrected & leaf means & share & change & ends kept\\
\midrule
(L), $0.3$ & $128$ & 7.444 & 1.357 & 1.925 & $1.16\%$ & 0.0091 & 0 / 195 / 0\\
 & $384$ & 10.070 & 1.233 & 1.926 & $0.93\%$ & 0.0055 & 0 / 200 / 0\\
 & $1152$ & 13.078 & 1.185 & 2.041 & $0.95\%$ & 0.0036 & 0 / 200 / 0\\
 & $3456$ & 16.298 & 1.255 & 2.272 & $0.70\%$ & 0.0025 & 0 / 200 / 0\\
 & $10368$ & 20.807 & 1.446 & 2.721 & $0.63\%$ & 0.0021 & 0 / 200 / 0\\
\midrule
(L), $1$ & $128$ & 2.144 & 0.805 & 1.041 & $1.68\%$ & 0.0073 & 0 / 73 / 35\\
 & $384$ & 3.030 & 0.679 & 0.972 & $1.56\%$ & 0.0035 & 0 / 65 / 6\\
 & $1152$ & 4.149 & 0.622 & 1.017 & $1.34\%$ & 0.0034 & 0 / 28 / 0\\
 & $3456$ & 5.738 & 0.659 & 1.174 & $0.83\%$ & 0.0017 & 0 / 10 / 0\\
 & $10368$ & 7.850 & 0.726 & 1.405 & $0.78\%$ & 0.0021 & 0 / 0 / 0\\
\midrule
(I), $0.3$ & $128$ & 3.362 & 1.499 & 1.529 & $0.74\%$ & 0.0032 & 4 / 196 / 9\\
 & $384$ & 5.266 & 1.901 & 1.925 & $0.69\%$ & 0.0029 & 0 / 200 / 0\\
 & $1152$ & 7.490 & 2.360 & 2.398 & $0.64\%$ & 0.0028 & 0 / 200 / 0\\
 & $3456$ & 9.698 & 2.802 & 2.863 & $0.58\%$ & 0.0027 & 0 / 200 / 0\\
 & $10368$ & 12.729 & 3.375 & 3.527 & $0.56\%$ & 0.0032 & 0 / 200 / 0\\
\midrule
(I), $1$ & $128$ & 1.349 & 0.920 & 0.994 & $0.90\%$ & 0.0051 & 0 / 83 / 17\\
 & $384$ & 1.778 & 0.937 & 1.028 & $0.81\%$ & 0.0022 & 0 / 79 / 1\\
 & $1152$ & 2.389 & 1.077 & 1.190 & $0.70\%$ & 0.0014 & 0 / 54 / 0\\
 & $3456$ & 3.095 & 1.267 & 1.418 & $0.67\%$ & 0.0014 & 0 / 47 / 0\\
 & $10368$ & 4.381 & 1.617 & 1.853 & $0.60\%$ & 0.0015 & 0 / 44 / 0\\
\midrule
(C), $0.3$ & $128$ & 6.767 & 2.472 & 2.710 & $0.83\%$ & 0.0161 & 0 / 200 / 3\\
 & $384$ & 9.992 & 2.979 & 3.249 & $0.78\%$ & 0.0071 & 0 / 200 / 0\\
 & $1152$ & 14.049 & 3.863 & 4.178 & $0.68\%$ & 0.0068 & 0 / 200 / 0\\
 & $3456$ & 18.123 & 4.804 & 5.195 & $0.60\%$ & 0.0084 & 0 / 200 / 0\\
 & $10368$ & 22.684 & 5.785 & 6.295 & $0.56\%$ & 0.0074 & 0 / 200 / 0\\
\midrule
(C), $1$ & $128$ & 2.049 & 1.165 & 1.288 & $1.23\%$ & 0.0102 & 0 / 86 / 9\\
 & $384$ & 3.009 & 1.280 & 1.437 & $0.83\%$ & 0.0035 & 0 / 82 / 0\\
 & $1152$ & 4.243 & 1.606 & 1.792 & $0.90\%$ & 0.0030 & 0 / 58 / 0\\
 & $3456$ & 5.678 & 2.040 & 2.233 & $0.71\%$ & 0.0039 & 0 / 57 / 0\\
 & $10368$ & 7.651 & 2.594 & 2.818 & $0.60\%$ & 0.0044 & 0 / 50 / 0\\
\bottomrule
\end{tabular}
\end{table}

\paragraph{Measure.} The error of an arm is $\int(\hat m-f)^2$ for its prediction $\hat m$, estimated on $10\,000$ uniform inputs without noise, the same for the four arms. The primary quantity is the mean error of arm 3 over the repetitions divided by the mean error of arm 1. It is a ratio of means because Corollary~\ref{cor:corr} compares expectations. Its $95\%$ interval is a Student interval for the logarithm of the ratio, with the paired errors and the delta method, mapped back by the exponential. The same ratios for arms 2 and 4 are secondary. So is the geometric mean of the ratios repetition by repetition, which can order the arms differently. Intervals are approximate and hold cell by cell, and $200$ repetitions do not guarantee their level. For each cell we therefore report the largest share of a single repetition in the mean error of arm 3, and the largest change of the ratio when one repetition is left out. Nothing was removed on this basis. We make no joint claim over the $30$ cells and define no overall success. The number of repetitions was not changed after looking at results, and all $30$ cells are reported. Runs made before this protocol were kept apart and do not enter the results.

\paragraph{Results.} The plan was run in full: $200$ repetitions in each of the $30$ cells, one cell per signal, noise level and sample size. We know of no deviation from the protocol. Table~\ref{tab:protocol} gives the three ratios and their intervals for every cell. The primary quantity is the ratio of arm 3, the corrected average.

In $7$ cells this ratio and its whole interval are below $1$. They are signal (L) with $\sigma=1$ at the five sizes, with ratios from $0.628$ to $0.822$, and signal (I) with $\sigma=1$ at $n=128$ and $n=384$, with ratios $0.921$ and $0.937$. There the corrected average has a smaller mean error than the joint refit.

In the other $23$ cells the ratio and its whole interval are above $1$, and the joint refit has the smaller mean error. The ratios go from $1.188$ to $1.446$ for signal (L) with $\sigma=0.3$, from $1.491$ to $3.373$ for signal (I) with $\sigma=0.3$, from $1.076$ to $1.614$ for signal (I) with $\sigma=1$ and $n\ge1152$, and from $1.153$ to $5.767$ for signal (C).

For signals (I) and (C), at each noise level, the ratio of arm 3 increases with $n$ from $n=384$ on, and the intervals at successive sizes do not overlap. For signal (L) it decreases, then increases. At each noise level its lowest value is at $n=1152$, and the intervals at $n=128$ and $n=10368$ lie above the one at $n=1152$.

The average without correction, arm 2, has a larger mean error than the joint refit in the $30$ cells, with ratios from $1.335$ to $22.600$. In every cell the interval of arm 3 lies below that of arm 2. The corrected leaf means, arm 4, have a larger mean error than the joint refit in $28$ cells, with ratios up to $6.276$. In $26$ of them the whole interval is above $1$. The interval contains $1$ in four cells: signal (L) with $\sigma=1$ at $n=128$, $384$ and $1152$, and signal (I) with $\sigma=1$ at $n=128$. Two of these four have a ratio below $1$: $0.973$ for signal (L) at $n=384$, and $0.995$ for signal (I).

\paragraph{Secondary results.} The ratios of arms 2 and 4 are in Table~\ref{tab:protocol}. Table~\ref{tab:secondary} gives the geometric means, the influence of one repetition and the ends of the grids. In every cell and for arms 2, 3 and 4, the geometric mean is on the same side of $1$ as the ratio of means. One repetition accounts for at most $1.68\%$ of the mean error of arm 3, and leaving one out changes the ratio by less than $0.9\%$ of its value. No prediction was truncated, in any arm.

An end of the extended grid was kept in $4$ choices out of $6000$ for arm 1, in $3807$ for arm 2 and in $80$ for arm 3. For arms 1 and 2 it was always the smallest penalty, $\frac13\,2^{-19}$. For arm 3 it was the smallest penalty in $20$ cases and the largest one, $\frac13\,2^{31}$, in $60$. So arm 2 was often tuned at the limit of its grid: in $2991$ of its $3000$ choices with $\sigma=0.3$, and in $816$ of its $3000$ choices with $\sigma=1$. A longer grid could change its ratios, and we did not measure by how much. The same caution applies to the primary ratio at $n=128$ and $n=384$, the only sizes where arm 1 or arm 3 kept an end. Of the $60$ choices of the largest penalty, $53$ are in cells where the corrected average has the smaller mean error.

No linear system of arm 1 had to be solved again. For arm 2, $59\,946\,644$ tree ridges were solved again, and $18\,974\,138$ for arm 3. A system used by both arms is counted in both. After this, all relative residuals were at most $10^{-10}$.

\paragraph{What the experiment does not show.} No theorem of this paper covers a procedure tuned on the data, so these numbers neither confirm nor contradict the theorems. For a penalty fixed in advance, Theorem~\ref{thm:joint} covers the joint refit only under its own conditions. It assumes $h=\frac1N+\frac2\tau<1$, and the penalty chosen by arm 1 has $h\ge1$ in $3926$ cases out of $6000$. When $h<1$, parts (a) and (b) cover signals (L) and (C) at every fixed penalty. Signal (I) has an interaction, so only part (c) covers it, at $\tau=N^{1/3}$. This value is not on our grid at any of the five sizes. We did not measure how optimistic the corrected cross-validation error is. Five sizes do not measure a rate. The results concern one dimension, one number of trees, three signals, two noise levels, uniform inputs and trees grown without the data. They say nothing about other settings, and in particular nothing about trees grown on the responses.
\section*{Use of AI tools}
Generative AI tools, Claude (Anthropic) and GPT (OpenAI), were used extensively in this work: to search for and check proofs, to write and test the code of the experiment and the numerical checks, to search the literature and to draft the text. The author takes full responsibility for all contents.

\bibliographystyle{plainnat}
\bibliography{refs}
\appendix
\renewcommand{\theequation}{\thesection.\arabic{equation}}
\counterwithin*{equation}{section}
\renewcommand{\thetheorem}{\thesection.\arabic{theorem}}
\counterwithin*{theorem}{section}
\section{Preliminaries}\label{app:prelim}

Throughout the appendices, $c$ and $C$ are positive constants that can change from line to line. They depend only on $d$, unless other parameters are named.

\subsection{The path of a uniform point}\label{app:path}

Let the inputs be uniform and the trees follow the uniform rule. We build a cut in two steps. Draw a uniform proportion $U$ for a first child, which we call the marked child. Then toss a fair coin, the \emph{orientation}, to decide whether the marked child is the lower or the upper one. Since $U$ and $1-U$ have the same law, this gives the prescribed cut. We call \emph{abstract tree} the binary tree with its proportions, without axes and orientations. A uniform point in a cell goes to the marked child with probability $U$. Given this choice, its coordinates, rescaled to the child, are again uniform and independent. This gives the following facts, which we use all the time.

\begin{enumerate}
\item[(P1)] The abstract tree and the routes of $x,x_1,\dots,x_n$ in it are independent of all axes and all orientations. The orientations are independent fair coins.
\item[(P2)] Let $v_0,v_1,\dots$ be the cells on the path of $x$. Let $R_l$ be the proportion of $v_l$ in $v_{l-1}$ and $J_l$ the axis cut at $v_{l-1}$. The $R_l$ are independent with density $2r$ on $(0,1)$, because a child is followed with a probability equal to its proportion. The choice of the marked or unmarked child is a fair coin independent of $R_l$. The axes $J_l$, $l\ge2$, are uniform, and independent of each other, of the abstract tree and of all routes.
\item[(P3)] Let $V_l=R_1\cdots R_l$ be the volume of $v_l$, let $L_{l,j}=\prod_{i\le l,\,J_i=j}R_i$ be its side along axis $j$, and let $N_l$ be the number of observations in $v_l$. Given the tree and the path, $N_l$ is $\Bin(n,V_l)$. Given the tree, the path and $N_1,\dots,N_l$, $N_{l+1}$ is $\Bin(N_l,R_{l+1})$. Given the tree, the path down to $v_l$ and $N_1,\dots,N_l$, $x$ and the observations in $v_l$ are independent and uniform in $v_l$. This last fact needs that nothing is known of their routes below $v_l$.
\item[(P4)] The centre of $v_l$ on axis $j$ is $\frac12+\sum_{i\le l,\,J_i=j}\epsilon_i\frac{1-R_i}2L_{i-1,j}$, where the $\epsilon_i=\pm1$ are independent fair signs, independent of all proportions, routes and axes.
\end{enumerate}
Moreover $-\ln R_l$ is exponential with rate $2$, and $\E R_l=\frac23$, $\E R_l^2=\frac12$. Every side of $v_l$ tends to $0$ almost surely, since every axis is cut infinitely often. The probability that $N_l\ge1$ is at most $n(2/3)^l$. So almost surely $x$ is separated from all observations at a finite depth, and the cell in the definition of $F_q$ exists.

If $S$ is binomial $(m,p)$ with $p>0$, then
\begin{equation}\label{eq:binom}
\E\frac1{S+1}=\frac{1-(1-p)^{m+1}}{(m+1)p}\le\frac1{mp}\qquad(m\ge1).
\end{equation}

\subsection{Proof of Proposition~\ref{prop:losses}}

We reduce the proof to dimension one, where the orthogonal polynomials are eigenvectors. Fix first the axes of the cuts along the path. Cuts on different axes are independent, and the mean of a product $\varphi_1(x_1)\cdots\varphi_d(x_d)$ on a cell is the product of the one-dimensional means. So it is enough to study $k$ nested uniform cuts on $[0,1]$. Let $T^{(k)}$ be the corresponding operator. For $k=0$ the cell is $[0,1]$, so $T^{(0)}\varphi=\int\varphi$.

\emph{Symmetry.} The kernel of $T^{(k)}$ at $(s,s')$ is the expectation of $\ind{s,s'\text{ in the same cell}}$ divided by the length of the cell. It is symmetric, so $T^{(k)}$ is self-adjoint.

\emph{Degree.} We show by induction that $T^{(k)}$ maps polynomials of degree at most $r$ to polynomials of degree at most $r$. Condition on the first threshold $z$ and set $Q=T^{(k-1)}(u^r)=\sum_{i\le r}q_iu^i$. The part with $s$ on the left of $z$ contributes to $T^{(k)}(s^r)$ the term $\int_s^1z^rQ(s/z)\,dz=\sum_iq_is^i\frac{1-s^{r-i+1}}{r-i+1}$. Its coefficient of $s^{r+1}$ is $-\kappa$ with $\kappa=\sum_iq_i/(r-i+1)$, and its other terms have degree at most $r$. By the reflection $s\mapsto1-s$, the right part for the function $s^r=(-1)^r(1-s)^r+\cdots$ contributes $-(-1)^r\kappa(1-s)^{r+1}$ up to degree $r$, plus terms coming from lower powers of $1-s$, which have degree at most $r$ by the same computation. The coefficient of $s^{r+1}$ there is $+\kappa$. The two cancel.

In dimension one, the polynomials of degree at most $r$ that are orthogonal to all those of smaller degree form a line. A self-adjoint operator that keeps the degree maps this line to itself. Hence the orthogonal polynomials are eigenvectors of $T^{(k)}$. So $T^{(k)}\varphi=(1-\ell)\varphi$ for $\varphi=\xi$ and for $\varphi=\xi^2-\frac1{12}$. Since a cell mean is an orthogonal projection, $\int\varphi\,T^{(k)}\varphi$ is the mean square of the cell mean. So $\ell\int\varphi^2$ is the expected variance of $\varphi$ in the cell of a uniform point.

Let the cell have centre $z$ relative to $\frac12$ and length $L$. The variance of $\xi$ in it is $L^2/12$, and $\E L^2=2^{-k}$. So $\ell=2^{-k}$. The variance of $\xi^2$ is $\frac13z^2L^2+\frac1{180}L^4$ and $\int(\xi^2-\frac1{12})^2=\frac1{180}$. By (P4) in dimension one,
\[
\E z^2L^2=\sum_{i=1}^k\tfrac14\,\E L_{i-1}^4\,\E\bigl[(1-R)^2R^2\bigr]\,2^{-(k-i)}=\frac1{120}\sum_{i=1}^k3^{-(i-1)}2^{-(k-i)}=\frac{2^{-k}-3^{-k}}{20},
\]
since $\E R^4=\frac13$ and $\E[(1-R)^2R^2]=\frac1{30}$. So $\ell=60\,\E z^2L^2+\E L^4=3\cdot2^{-k}-2\cdot3^{-k}$.

After $p$ cuts with uniform axes, the number of cuts on axis $j$ is $\Bin(p,\frac1d)$, so $\E2^{-k_j}=(1-\frac1{2d})^p$ and $\E3^{-k_j}=(1-\frac2{3d})^p$. This gives $L_1$ and $L_2$. For $\xi_i\xi_j$ the factor kept is $(1-2^{-k_i})(1-2^{-k_j})$, with $\E2^{-k_i-k_j}=(1-\frac1d)^p$. This gives $L_{11}$. \qed

\subsection{Existence, uniqueness and nonnegative weights}\label{app:clip}

\begin{lemma}\label{lem:clip}
Problems \eqref{eq:joint} and \eqref{eq:treeridge} have a unique minimiser, which is linear in the responses. For \eqref{eq:treeridge} with uniform inputs and the uniform rule, almost surely
\[
h_t(x)=\sum_{i=1}^nw_i(x)\,y_i,\qquad w_i(x)\ge0,\quad\sum_iw_i(x)=1,
\]
and the $w_i(x)$ depend only on the abstract tree and the routes of $x,x_1,\dots,x_n$. If all responses lie in an interval $I$, so does the fitted value at every node.
\end{lemma}

\begin{proof}
Moving a node value into the range of the responses never increases the cost, and this gives nonnegative weights. The features of a point are square-summable, so predictions are absolutely convergent series, by Cauchy--Schwarz. The criterion is a continuous, strictly convex function of $(b,w)$. It is coercive: the penalty bounds $w$, and then the residuals bound $b$. So it has a unique minimiser. The normal equations are linear in the responses.

Consider one tree with penalty $\lambda$. Write $z_v$ for the value of node $v$, that is $b$ plus the increments $w_u\sqrt{\omega(u)}$ along the path from the root to $v$. The criterion is
\begin{equation}\label{eq:nodeform}
\sum_i(y_i-z(x_i))^2+\lambda\sum_{v\ne{\rm root}}\frac{(z_v-z_{{\rm pa}(v)})^2}{\omega(v)},
\end{equation}
where ${\rm pa}(v)$ is the parent of $v$ and $z(x_i)$ is the limit of $z_v$ along the path of $x_i$. Replace every $z_v$ by its projection on $I$. This map is a contraction and commutes with limits, so no term of \eqref{eq:nodeform} increases. By uniqueness, all fitted values lie in $I$. With responses $\ind{i=k}$ and $I=[0,1]$ this gives $w_k(x)\ge0$. With constant responses it gives $\sum_iw_i(x)=1$. The criterion \eqref{eq:nodeform} involves only the tree, its depths and the routes, not the volumes, axes or orientations.
\end{proof}

We use the same argument with a fixed value at one node. If the value at the parent of $v$ is imposed, the fitted values below lie in the interval spanned by that value and the responses in $v$.

We also use the \emph{node equations}. Setting to zero the derivative of the criterion in $w_v$ and in $b$ gives
\begin{equation}\label{eq:nodeeq}
z_v-z_{{\rm pa}(v)}=\frac{\omega(v)}\lambda\sum_{i:\,x_i\in v}(y_i-h(x_i)),\qquad \sum_ih(x_i)=\sum_iy_i .
\end{equation}

\subsection{Risk, projections and noise}\label{app:risk}

Let $\bar W_i(x)\ge0$, $\sum_i\bar W_i(x)=1$, be the weights of $\hb$ or of $F_q$. They depend only on the trees and the inputs. For a function $g$ write $\bar Hg(x)=\sum_i\bar W_i(x)g(x_i)$. Given the trees, the inputs and $x$, the errors $y_i-f(x_i)$ are centred, uncorrelated and of variance $\sigma^2$. With $\hat m=\hb$ or $F_q$,
\begin{equation}\label{eq:riskdec}
\risk:=\E(A+B\hat m(x)-f(x))^2=\E(A+B\bar Hf(x)-f(x))^2+\sigma^2B^2\,\E\sum_i\bar W_i(x)^2 .
\end{equation}

Let $e_j=\sqrt{12}\,\xi_j$ and $e_{12}=e_1e_2$. Together with $1$ they are orthonormal. Reflect one coordinate, for all points and all cuts together. This changes no law and no weight. So
\begin{equation}\label{eq:parity}
\E[\varphi(x)\,\bar H\varphi'(x)]=0
\end{equation}
whenever $\varphi$ and $\varphi'$ have different parities in some coordinate about $\frac12$. For $f$ as in \eqref{eq:signal}, $f=\mu+b_1e_1+b_2e_2+b_{12}e_{12}$ with $b_j=u_j/\sqrt{12}$ and $b_{12}=v/12$. Put $\bar M_1=\E[e_1(x)\bar He_1(x)]$. Projecting $A+B\bar Hf-f$ on $e_1$ and on a function $G_0\ne0$ orthogonal to $1$ and $f$ gives, by Cauchy--Schwarz,
\begin{equation}\label{eq:twoproj}
\risk\ge b_1^2\,(1-B\bar M_1)^2,\qquad \risk\ge B^2\,\frac{(\E[G_0(x)\bar Hf(x)])^2}{\norm{G_0}^2}.
\end{equation}

\begin{lemma}[Noise from close neighbours]\label{lem:noise}
Let $0<h\le1$ and $m_0\ge0$, and suppose that $\E\sum_i\bar W_i(x)\,\ind{\prod_j|x_j-x_{ij}|\le h}\ge m_0$. Then
\[
\E\sum_i\bar W_i(x)^2\ \ge\ \frac{m_0^2}{2^d\,n\,h\,(1+\ln(1/h))^{d-1}} .
\]
\end{lemma}

\begin{proof}
Few observations are close to $x$, so weight put on them is concentrated. Let $B_h$ be the number of $i$ with $\prod_j|x_j-x_{ij}|\le h$. Cauchy--Schwarz gives $m_0^2\le\E\sum_i\bar W_i^2\;\E B_h$. Given $x$, the distances $|x_j-x_{ij}|$ are independent with densities at most $2$. So $\E B_h\le2^dn\,|\{s\in[0,1]^d:\prod s_j\le h\}|$, and this volume is $h\sum_{k<d}\frac{(\ln(1/h))^k}{k!}\le h(1+\ln(1/h))^{d-1}$, because minus the logarithm of the product is a sum of $d$ standard exponential variables.
\end{proof}
\section{The joint refit: proof of Theorem~\ref{thm:joint}}\label{app:joint}

The ridge fit is nearly as good as a comparator built from the roots, and its variance is bounded by the trace of its kernel.

\step{Step 1. From the observations to a new point.} Let $(x_N,y_N)$ be one more observation, independent, with the same law. Let $\phi(x)$ be the vector with coordinates $\sqrt{\omega(v)/K}\,\ind{x\in v}$, over all trees $t$ and nodes $v$ other than roots. Then $\norm{\phi(x)}^2=1$, and $\norm{\phi(x)-\phi(x')}^2\le2$ since the coordinates are nonnegative. Let $H$ be the smoother of \eqref{eq:joint} on the $N$ observations. Centring gives
\[
H=\tfrac1N\one\one^\top+S,\qquad S=B(B+\tau I)^{-1},\qquad B_{ik}=\ip{\phi(x_i)-\bar\phi}{\phi(x_k)-\bar\phi},
\]
with $\bar\phi$ the mean of the $\phi(x_i)$. One has $B\one=0$, $B_{ii}\le\frac1N\sum_k\norm{\phi(x_i)-\phi(x_k)}^2\le2$ and $\tr B=\frac1{2N}\sum_{i,k}\norm{\phi(x_i)-\phi(x_k)}^2\le N$. For $s\ge0$, $\frac s{s+\tau}\le\frac s\tau$ and $(\frac s{s+\tau})^2\le\min(1,\frac s{4\tau})$. Hence
\begin{equation}\label{eq:smoother}
H_{ii}\le\frac1N+\frac2\tau=h,\qquad S^2\preceq I,\qquad S^2\preceq\frac B{4\tau},\qquad \tr H^2=1+\tr S^2 .
\end{equation}

Let $\hat f^{(i)}$ be the fit without observation $i$. If $y_i$ is replaced by $\hat f^{(i)}(x_i)$, the fit on $N$ observations is $\hat f^{(i)}$, because the added term is then zero at the old minimiser. So $\hat f^{(i)}(x_i)=H_{ii}\hat f^{(i)}(x_i)+\sum_{k\ne i}H_{ik}y_k$. Write $F_i=f(x_i)$ and $\eps_i=y_i-F_i$. Then
\[
(1-H_{ii})(\hat f^{(i)}(x_i)-F_i)=-[(I-H)F]_i+\sum_{k\ne i}H_{ik}\eps_k .
\]
Divide by $1-H_{ii}\ge1-h>0$ and take the expected square given the trees and the inputs. It is at most $(1-h)^{-2}\bigl([(I-H)F]_i^2+\sigma^2\sum_kH_{ik}^2\bigr)$. Take the mean over $i$ and use $\sum_{i,k}H_{ik}^2=\tr H^2$. The $N$ observations are exchangeable given the trees, so the squared errors $(\hat f^{(i)}(x_i)-F_i)^2$ have the same expectation, which for $i=N$ is the risk of $\hat f$. Hence
\begin{equation}\label{eq:loo}
\E(\hat f(x)-f(x))^2\le(1-h)^{-2}\,\E\Bigl[\frac1N\norm{(I-H)F}^2+\frac{\sigma^2}N(1+\tr S^2)\Bigr].
\end{equation}

\step{Step 2. Bias, additive case.} Let $D_j=f_j'$. For $s\in[0,1]$, absolute continuity gives
\[
f_j(s)=\tfrac12(f_j(0)+f_j(1))+\int_0^1D_j(\theta)\bigl(\ind{s>\theta}-\tfrac12\bigr)d\theta .
\]
Write $K=dm$. Let $j_t$ and $\theta_t$ be the axis and the threshold of the root of tree $t$, and $\delta_t=D_{j_t}(\theta_t)/m$. The comparator is
\[
g(x)=b+\sum_t\delta_t\bigl(\ind{x_{j_t}>\theta_t}-\tfrac12\bigr),\qquad b=\mu+\tfrac12\sum_j(f_j(0)+f_j(1)).
\]
Each axis is used by $m$ roots, so $\E g(x)=f(x)$ for each fixed $x$, the expectation being over the trees. The terms are independent and the brackets are $\pm\frac12$, so $\E(g(x)-f(x))^2\le\frac14\sum_t\E\delta_t^2=\frac14\cdot\frac Vm=\frac{dV}{4K}$. In terms of the features, $g=b+\ip w\phi$ with coefficients $\pm\frac{\delta_t}2\sqrt{K/\omega_1}$ on the two children of the root of tree $t$. Since $\omega_1=\frac12$, $\norm w^2=K\sum_t\delta_t^2$, of expectation $dV$. Lemma~\ref{lem:price} with $\lambda=\tau$, and the independence of the trees and the inputs, give
\begin{equation}\label{eq:biasadd}
\E\frac1N\norm{(I-H)F}^2\le\frac{dV}{4K}+\frac{\tau dV}{2N}.
\end{equation}

\step{Step 3. Variance, part (a).} By \eqref{eq:smoother}, $\tr S^2\le\frac{\tr B}{4\tau}\le\frac N{4\tau}$. With \eqref{eq:loo} and \eqref{eq:biasadd} this proves (a).

\step{Step 4. Variance, part (b).} For $\ell\ge0$ let $P_\ell$ be the orthogonal projection of $L^2([0,1])$ on functions that are constant on the $2^\ell$ dyadic intervals of length $2^{-\ell}$. Let $D_0=P_0$ and $D_\ell=P_\ell-P_{\ell-1}$ for $\ell\ge1$. Let $\mathcal V_L$ be the sum of the ranges of $D_{\ell_1}\otimes\cdots\otimes D_{\ell_d}$ over $|\ell|\le L$. The range of $D_0$ has dimension $1$ and the range of $D_\ell$ has dimension $2^{\ell-1}$. So $\dim\mathcal V_L=M_L$.

\emph{Every box is close to $\mathcal V_L$.} Let $I$ be an interval. Then $\norm{D_0\one_I}^2\le1$. For $\ell\ge1$, $\norm{D_\ell\one_I}^2\le\norm{(I-P_{\ell-1})\one_I}^2$. Only the dyadic intervals of length $2^{-(\ell-1)}$ that contain an end of $I$ contribute. There are at most two, each contributing at most $\frac14 2^{-(\ell-1)}$. So $\norm{D_\ell\one_I}^2\le2^{-\ell}$ for all $\ell\ge0$. The indicator of a box $Q=\prod I_j$ is a product, and the tensor projections are orthogonal with sum the identity. So the squared distance from $\one_Q$ to $\mathcal V_L$ is $\sum_{|\ell|>L}\prod_j\norm{D_{\ell_j}\one_{I_j}}^2\le\eta_L$.

\emph{Trace.} The functions of $\mathcal V_L$ are constant inside each box of the dyadic grid of side $2^{-L}$. As $x$ has a density, almost surely no observation is on a face of these boxes, so $g(x_i)$ is well defined for $g\in\mathcal V_L$. Let $D=I-\frac1N\one\one^\top$ and let $\Pi$ be the orthogonal projection of $\R^N$ on $\{D(g(x_i))_i:g\in\mathcal V_L\}$. Constants are in $\mathcal V_L$, so $\Pi$ has rank at most $M_L-1$. By \eqref{eq:smoother},
\[
\tr S^2=\tr(\Pi S^2)+\tr((I-\Pi)S^2)\le M_L-1+\frac1{4\tau}\tr((I-\Pi)B).
\]
Since $B=\frac1K\sum_t\sum_v\omega(v)(D\zeta_v)(D\zeta_v)^\top$ with $\zeta_v=(\ind{x_i\in v})_i$, the last trace is $\frac1K\sum_t\sum_v\omega(v)\norm{(I-\Pi)D\zeta_v}^2$, the sum being over nodes other than roots. For every $g\in\mathcal V_L$, $\norm{(I-\Pi)D\zeta_v}^2\le\sum_i(\ind{x_i\in v}-g(x_i))^2$. Take the expectation over the inputs at fixed trees, with $g$ either the projection of $\one_v$ on $\mathcal V_L$ or $0$. The density is at most $\rho$, so the result is at most $\rho N\min(\eta_L,{\rm vol}(v))$. There are $2^p$ nodes of depth $p$, of total volume $1$. So in each tree
\[
\sum_v\omega(v)\min(\eta_L,{\rm vol}(v))\le\sum_{p\ge1}2^{-p}\min(2^p\eta_L,1)=\sum_{p\ge1}\min(\eta_L,2^{-p})\le\eta_L\bigl(2+\log_2^+\tfrac1{\eta_L}\bigr).
\]
The last step is clear if $\eta_L\ge\frac12$. Otherwise let $p_0$ be the integer part of $\log_2(1/\eta_L)$: the sum is at most $p_0\eta_L+2^{-p_0}\le(p_0+2)\eta_L$. Hence $\E\tr S^2\le M_L-1+\frac{\rho N}{4\tau}\eta_L(2+\log_2^+\frac1{\eta_L})$. With \eqref{eq:loo} and \eqref{eq:biasadd} this proves (b). Step~2 uses balanced roots with uniform thresholds. Steps~1, 3 and~4 use only that cuts ignore the data, that weights are $\omega_p$ and, for Step~4, that cells are boxes.

\step{Step 5. Bias, part (c).} Now the uniform rule holds. Let $S=\{j_1<\dots<j_r\}$. Use the trees whose root cuts $j_1$, and in them the path that always goes to the upper child. We say that the tree \emph{fits} $S$ if this path cuts $j_2,\dots,j_r$ next, in this order. Among the $K/d$ trees with root axis $j_1$, each fits $S$ with probability $d^{-(r-1)}$. The thresholds $\theta=(\theta_1,\dots,\theta_r)$ are then independent and uniform on $[0,1]$, because each axis is cut for the first time. The node of depth $r$ on this path is $\{x_{j_i}>\theta_i,\,i\le r\}$. Give it the coefficient $\delta_{S,t}=\psi_S(\theta)d^r/K$, and $0$ if the tree does not fit $S$. The sum over $t$ of these terms is an unbiased estimate of the term $S$ of \eqref{eq:mixclass}, and $\sum_t\E\delta_{S,t}^2=\frac Kd\,d^{-(r-1)}\frac{d^{2r}}{K^2}\norm{\psi_S}^2=\frac{d^r}K\norm{\psi_S}^2$. The comparator $g$ is $\mu$ plus the sum of these terms over $S$ and $t$, so $\E g(x)=f(x)$ for each fixed $x$. A tree fits at most one $S$ of each size, so it contributes at most $d$ nonzero terms, at different depths. These can be dependent, but the trees are independent. So the variance of $g(x)$ is a sum over the trees, and Cauchy--Schwarz inside each tree gives
\[
\E(g(x)-f(x))^2\le d\sum_{S}\sum_t\E\delta_{S,t}^2\le\frac dK\sum_Sd^{|S|}\norm{\psi_S}^2\le\frac{dV_{\rm mix}}K .
\]
Its coefficients in the dictionary are $\delta_{S,t}\sqrt{K/\omega_{|S|}}$, so $\E\norm w^2=K\sum_{S,t}2^{|S|}\E\delta_{S,t}^2=V_{\rm mix}$. Lemma~\ref{lem:price} gives
\begin{equation}\label{eq:biasmix}
\E\frac1N\norm{(I-H)F}^2\le\frac{dV_{\rm mix}}K+\frac{\tau V_{\rm mix}}{2N}.
\end{equation}

\step{Step 6. The rate.} Take $\tau=N^{1/3}$, $K\ge N^{2/3}$, $N\ge64$, and let $L$ be the smallest integer with $2^L\ge N^{1/3}$. Then $h\le\frac1{64}+\frac12<1$. The bias \eqref{eq:biasmix} is at most $(d+1)V_{\rm mix}N^{-2/3}$. There are $\binom{s+d-1}{d-1}$ vectors $\ell$ with $|\ell|=s$. So $M_L\le\sum_{s\le L}\binom{s+d-1}{d-1}2^s\le C2^L(1+L)^{d-1}\le CN^{1/3}(1+\ln N)^{d-1}$. Similarly $2^{-L-1}\le\eta_L\le C2^{-L}(1+L)^{d-1}$, hence $\frac N\tau\eta_L(2+\log_2^+\frac1{\eta_L})\le CN^{2/3}N^{-1/3}(1+\ln N)^d$. So the variance term in \eqref{eq:loo} is at most $C(1+\rho)\sigma^2N^{-2/3}(1+\ln N)^d$. This proves (c). \qed
\section{Leaf means: proofs of Theorems~\ref{thm:leaf} and~\ref{thm:leafcorr}}\label{app:leaf}

\subsection{One cut at a time}

Consider one tree whose root axis is uniform, and suppose that the root holds $m\ge1$ observations. Fix $q$ with $1\le q\le m$. Let $x'$ be uniform among the observations of the last cell on the path of $x$ that holds at least $q$ of them, and $\Delta_j=\xi_j-\xi'_j$. Let $s=1/d\le\frac12$ and, for $r=1,2$,
\[
D_r(m)=12^r\,\E\prod_{j=1}^r\xi_j\Delta_j .
\]
By symmetry between axes, the left side of \eqref{eq:closed} is $6\cdot\frac{D_1(n)}{12}\cdot2-D_2(n)=D_1(n)-D_2(n)$.

Let $U=R_1$ and let $M=N_1$ be the number of observations that stay with $x$ after the first cut. For $0\le k\le m$,
\[
P_{mk}:=\P(M=k)=\int_0^12u\binom mku^k(1-u)^{m-k}du=\frac{2(k+1)}{(m+1)(m+2)},
\]
and given $M=k$, $U$ has a beta law with parameters $k+2$ and $m-k+1$. Put
\[
a_{mk}=\E[U^2\mid M=k]=\frac{(k+2)(k+3)}{(m+3)(m+4)},\qquad b_{mk}=\frac{3(m-k)(m-k+1)}{m(m+3)} .
\]

\begin{lemma}[One-cut recursion]\label{lem:rec}
For $1\le q\le m$ and $r=1,2$,
\begin{equation}\label{eq:rec}
D_r(m)=1-\sum_{k=q}^mP_{mk}\Bigl[rs\,b_{mk}+(1-rs+rs\,a_{mk})(1-D_r(k))\Bigr].
\end{equation}
In another form, with $p_m=\P(M<q)=\frac{q(q+1)}{(m+1)(m+2)}$,
\begin{equation}\label{eq:rec2}
D_r(m)=\sum_{k=q}^mP_{mk}(1-rs+rs\,a_{mk})D_r(k)+Z_r,\qquad (1-rs)\,p_m\le Z_r\le3\,p_m .
\end{equation}
\end{lemma}

\begin{proof}
If $x'$ were always drawn at the root, the moment would be exactly $1$. We compute what a descent changes. Let $j$ be the axis of the first cut, and condition on $U$, $M=k$ and $j$.

\emph{Drawing at the root.} Suppose that $x'$ is uniform among the $m$ observations of the root. For an axis $i\ne j$, $\xi_i$ and $\xi_i'$ are independent and uniform, also given which points go to which child, so the factor of axis $i$ is $12\E\xi_i(\xi_i-\xi_i')=1$. On axis $j$, by (P4), the child of $x$ has its centre at $\pm\frac{1-U}2$ and its sibling at $\mp\frac U2$. The observation $x'$ is in the child of $x$ with probability $k/m$. So
\[
12\,\E[\xi_j\Delta_j\mid U,k]=U^2+3(1-U)^2-3(1-U)^2\frac km+3U(1-U)\Bigl(1-\frac km\Bigr)=U^2+3(1-U)\Bigl(1-\frac km\Bigr).
\]
Given $M=k$, the mean of $3(1-U)(1-\frac km)$ is $b_{mk}$. The cut is on one of the first $r$ axes with probability $rs$. So the conditional moment is $E_k:=1-rs+rs(a_{mk}+b_{mk})$. It is in $[1-rs,3]$, and $\sum_{k=0}^mP_{mk}E_k=1$, since without conditioning the moment is $1$.

\emph{Descending.} If $k\ge q$, the final cell is in the child of $x$. On the cut axis, $\xi_j=z+U\zeta$ and $\xi_j'=z+U\zeta'$, with $z$ the centre of the child and $\zeta,\zeta'$ the coordinates rescaled to it. So $\xi_j\Delta_j=zU(\zeta-\zeta')+U^2\zeta(\zeta-\zeta')$. The first term vanishes in expectation, by reflection of axis $j$ inside the child, which changes no other factor. The other axes do not change. So the conditional moment is $(1-rs+rs\,a_{mk})D_r(k)$, where we used that the cuts below the child are those of a fresh tree with a uniform root axis.

If $k<q$ the draw is at the root. Hence $D_r(m)=\sum_{k<q}P_{mk}E_k+\sum_{k\ge q}P_{mk}(1-rs+rs\,a_{mk})D_r(k)$. This is \eqref{eq:rec2} with $Z_r=\sum_{k<q}P_{mk}E_k$. Replacing $\sum_{k<q}P_{mk}E_k$ by $1-\sum_{k\ge q}P_{mk}E_k$ gives \eqref{eq:rec}.
\end{proof}

In \eqref{eq:rec} and \eqref{eq:rec2} the term $k=m$ has a coefficient at most $P_{mm}=\frac2{m+2}<1$. It can be moved to the left side, so inequalities propagate by induction on $m$.

\begin{lemma}\label{lem:D1}
For $1\le q\le m$: \textup{(i)} $\frac{q+1}{m+1}\le D_1(m)\le1$. \textup{(ii)} $D_1(m)\ge(1-\frac1d)\,e^{-\alpha/q}\,(q/m)^\alpha$.
\end{lemma}

\begin{proof}
Both lower bounds are subsolutions of the recursion.

(i) Let $\ell_m=\frac{q+1}{m+1}$, $t=m-q$, $T_3=t(t+1)(t+2)$ and $Q_j=\prod_{i=1}^j(m+i)$. The sums below run over $q\le k\le m$ and are finite sums of polynomials:
\begin{equation}\label{eq:sums}
\begin{aligned}
A_m&:=1-\ell_m-\sum_kP_{mk}(1-\ell_k)=\frac{t(q+1)}{Q_2},\\
S_m&:=\sum_kP_{mk}b_{mk}=\frac{T_3(m+3q+3)}{2mQ_3},\\
T_m&:=S_m-\sum_kP_{mk}(1-a_{mk})(1-\ell_k)=\frac{2(q+1)T_3(2m+9)}{3mQ_4}.
\end{aligned}
\end{equation}
To check them: the sum in $A_m$ is $\frac{t(t+1)}{Q_2}$. With $i=m-k$, $S_m=\frac6{mQ_3}\sum_{i=0}^t(m+1-i)\,i(i+1)$, where $\sum i(i+1)=\frac{T_3}3$ and $\sum i^2(i+1)=\frac{T_3(3t+1)}{12}$. With $i=k-q$, the sum in $T_m$ is $\frac2{Q_4}\sum_{i=0}^ti(t+1-i)(m+q+6+i)=\frac{T_3(3m+q+13)}{6Q_4}$.

By \eqref{eq:rec},
\[
D_1(m)-\ell_m=A_m-sT_m+\sum_kP_{mk}(1-s+s\,a_{mk})(D_1(k)-\ell_k).
\]
If $t=0$ then $A_m=T_m=0$. If $t>0$, then $t\le m-1$ gives $\frac{T_m}{A_m}=\frac{2(t+1)(t+2)(2m+9)}{3m(m+3)(m+4)}\le\frac{2(m+1)(2m+9)}{3(m+3)(m+4)}\le\frac43$. As $s\le\frac12$, $A_m-sT_m\ge0$. By induction on $m$, $D_1(m)\ge\ell_m$. The upper bound follows in the same way from \eqref{eq:rec} written for $1-D_1$, all of whose terms are nonnegative.

(ii) Write $k=m+1$, $j=k'+1$ for the counts that include $x$, and $\bar e_k=D_1(k-1)$. By \eqref{eq:rec2}, for $k\ge q+1$,
\begin{equation}\label{eq:sub}
\bar e_k\ge\frac{(1-s)q(q+1)}{k(k+1)}+\sum_{j=q+1}^k\Bigl[\frac{2(1-s)j}{k(k+1)}+\frac{2s\,j(j+1)(j+2)}{k(k+1)(k+2)(k+3)}\Bigr]\bar e_j .
\end{equation}
Let $\sigma_k=(1-s)\prod_{i=q}^{k-1}\frac i{i+\alpha}=\kappa\frac{\Gamma(k)}{\Gamma(k+\alpha)}$ with $\kappa=(1-s)\frac{\Gamma(q+\alpha)}{\Gamma(q)}$. The number $\alpha$ solves
\begin{equation}\label{eq:alpha}
\frac{2(1-s)}{2-\alpha}+\frac{2s}{4-\alpha}=1,\qquad\text{that is}\quad\alpha^2-4\alpha+4s=0 .
\end{equation}
By telescoping,
\begin{align*}
\sum_{j=q+1}^kj\,\sigma_j&=\frac\kappa{2-\alpha}\Bigl[\frac{\Gamma(k+2)}{\Gamma(k+\alpha)}-\frac{\Gamma(q+2)}{\Gamma(q+\alpha)}\Bigr],\\
\sum_{j=q+1}^kj(j+1)(j+2)\,\sigma_j&=\frac\kappa{4-\alpha}\Bigl[\frac{\Gamma(k+4)}{\Gamma(k+\alpha)}-\frac{\Gamma(q+4)}{\Gamma(q+\alpha)}\Bigr].
\end{align*}
Insert $\sigma$ in the right side of \eqref{eq:sub}. The first terms of the brackets give $\sigma_k$, by \eqref{eq:alpha}. Moreover $\kappa\frac{\Gamma(q+2)}{\Gamma(q+\alpha)}=(1-s)q(q+1)$, and $\kappa\frac{\Gamma(q+4)}{\Gamma(q+\alpha)}\le(1-s)q(q+1)(k+2)(k+3)$ since $k\ge q+1$. So the other terms add up to at least $\frac{(1-s)q(q+1)}{k(k+1)}\bigl[1-\frac{2(1-s)}{2-\alpha}-\frac{2s}{4-\alpha}\bigr]=0$. Hence $\sigma_k$ is at most the right side of \eqref{eq:sub} computed at $\sigma$. The coefficients are nonnegative and that of $\bar e_k$ is less than $1$, so $\bar e_k\ge\sigma_k$ by induction. Finally $\prod_{i=q}^m\frac i{i+\alpha}\ge\exp(-\alpha\sum_{i=q}^m\frac1i)\ge e^{-\alpha/q}(q/m)^\alpha$.
\end{proof}

\subsection{Proof of Theorem~\ref{thm:leaf}}

\step{Part (a).} Each tree puts weight on some observations that are potential neighbours of $x$, and there are few of them. Let $C$ be the final cell of $x$ in a given tree and $N(C)$ its number of observations.

\emph{Law of $N(C)$.} Let $q\le e\le n$. By the formula for $P_{mk}$, when the count along the path first falls below $e$, it falls on $k\in\{0,\dots,e-1\}$ with probability proportional to $k+1$, wherever it comes from. And $N(C)\ge e$ if and only if this first value is less than $q$. So
\[
\P(N(C)\ge e)=\frac{\sum_{k<q}(k+1)}{\sum_{k<e}(k+1)}=\frac{q(q+1)}{e(e+1)} .
\]
Summation by parts gives $\E\frac q{N(C)}=1-q^2(q+1)\sum_{e=q+1}^n\frac1{(e-1)e^2(e+1)}$. With $c_e=\frac1{3(e-1)^2e}$ one has $c_e-c_{e+1}=\frac{3e-1}{3(e-1)^2e^2(e+1)}\ge\frac1{(e-1)e^2(e+1)}$. So the sum is at most $c_{q+1}=\frac1{3q^2(q+1)}$, and
\begin{equation}\label{eq:twothirds}
\E\frac q{N(C)}\ge\frac23 .
\end{equation}

\emph{Potential neighbours.} Let $\mathcal P$ be the set of $i$ such that the closed box with opposite corners $x$ and $x_i$ contains fewer than $q$ other observations. In a cell $C$ that contains $x$, take the $q$ observations closest to $x$ in $\ell_1$ norm. The box between $x$ and one of them is inside $C$, and any observation in it is closer to $x$. So these $q$ observations are in $\mathcal P$. The weights $\bar W_i$ of $F_q$ thus satisfy $\sum_{i\in\mathcal P}\bar W_i\ge\frac1K\sum_t\frac q{N(C_t)}$. Two uses of Cauchy--Schwarz and \eqref{eq:twothirds} give
\[
\E\sum_i\bar W_i^2\ge\E\frac{(\sum_{\mathcal P}\bar W_i)^2}{|\mathcal P|}\ge\frac{(\E\sum_{\mathcal P}\bar W_i)^2}{\E|\mathcal P|}\ge\frac4{9\,\E|\mathcal P|} .
\]

\emph{Counting them.} Given $x$, the distances $|x_j-x_{1,j}|$ are independent with densities at most $2$. So $\E|\mathcal P|\le2^dM_d(n)$ with $M_d(n)=n\int_{[0,1]^d}\P(\Bin(n-1,\prod_js_j)<q)\,ds$. This is the mean number, among $n$ uniform points of $[0,1]^d$, of points that dominate fewer than $q$ others in every coordinate. Order the points by their last coordinate. The $i$-th one can only dominate the first $i-1$, and the other coordinates are independent of this order. So $M_d(n)=\sum_{i=1}^n\frac{M_{d-1}(i)}i$, with $M_1(n)=\min(n,q)$. Since $M_{d-1}(i)\le i$ and $M_{d-1}$ is nondecreasing, $M_d(n)\le q+M_{d-1}(n)\ln(n/q)$. By induction $M_d(n)\le q(1+\ln(n/q))^{d-1}$. With \eqref{eq:riskdec} for $A=0$, $B=1$, this proves (a).

\step{Part (b).} A linear signal loses the share $D_1(n)$. Let $f=\mu+\ip\beta x$ and $\bar f=f-\E f(x)$. By \eqref{eq:parity}, $\E[\bar f(x)(f(x)-\bar Hf(x))]=\sum_j\beta_j^2\,\E[\xi_j(\xi_j-\bar H\xi_j)]$. As $K$ is a multiple of $d$, the mean over trees is that of one tree with a uniform root axis. So this equals $\frac{\norm\beta^2}{12}D_1(n)=\Var f(x)\,D_1(n)$. By Cauchy--Schwarz, $\E(\bar Hf(x)-f(x))^2\ge\Var f(x)\,D_1(n)^2$. Lemma~\ref{lem:D1} (ii), \eqref{eq:riskdec} and part (a) prove (b).

\step{Part (c).} Put $z=q/n$ and $z_0=\Lambda_n^{-1/(1+2\alpha)}$. By (a) and (b) the risk is at least $c\,(\Var f(x)\,z^{2\alpha}+\frac{\sigma^2}{\Lambda_nz})$. If $z\ge z_0$ the first term is at least $c\Var f(x)\,\Lambda_n^{-a}$. If $z<z_0$ the second is at least $c\,\sigma^2\Lambda_n^{-1+1/(1+2\alpha)}=c\,\sigma^2\Lambda_n^{-a}$. \qed

\subsection{Proof of Theorem~\ref{thm:leafcorr} (a)}

We subtract the two recursions and bound the sum over $k$ as a whole. A single term of this sum can be negative. Let $E(m)=D_1(m)-D_2(m)$. Subtract \eqref{eq:rec} for $r=2$ and $r=1$:
\[
E(m)=\sum_{k=q}^mP_{mk}\Bigl[s\,b_{mk}-s(1-a_{mk})(1-D_1(k))+(1-2s+2s\,a_{mk})E(k)\Bigr].
\]
By Lemma~\ref{lem:D1} (i), $1-D_1(k)\le1-\ell_k$. So by \eqref{eq:sums}
\[
E(m)\ge sT_m+\sum_{k=q}^mP_{mk}(1-2s+2s\,a_{mk})E(k).
\]
Since $s\le\frac12$ the coefficients are nonnegative, and $T_m\ge0$. By induction $E(m)\ge0$ and then $E(m)\ge sT_m$. For $m=n$ this is \eqref{eq:closed}. \qed

\subsection{Proof of Theorem~\ref{thm:leafcorr} (b)}

We use the test function $G$ of \eqref{eq:G}. It is orthogonal to $1$ and $f$, since $\int\xi_1^2(144\xi_2^2-6)=\frac12$, $\int\xi_2^2(144\xi_1^2-6)=\frac12$ and $\int144\,\xi_1^2\xi_2^2=1$. As $K$ is a multiple of $d$, all expectations below that are linear in the trees are those of one tree with a uniform root axis. By \eqref{eq:parity},
\[
\E[G(x)\bar Hf(x)]=\E\bigl[\xi_1\xi_1'(144\xi_2^2-6)+\xi_2\xi_2'(144\xi_1^2-6)-144\,\xi_1\xi_2\xi_1'\xi_2'\bigr].
\]
Replace $\xi_j'$ by $\xi_j-\Delta_j$ in the left side of \eqref{eq:closed} and expand. The terms without $\xi'$ add up to $\E[6\xi_1^2+6\xi_2^2-144\xi_1^2\xi_2^2]=0$, and the others are the display above. So $\E[G\bar Hf]=E(n)$. Also $\bar M_1=1-D_1(n)\in[0,1]$. By \eqref{eq:twoproj} and \eqref{eq:riskdec}, $\risk$ is at least each of three terms, hence at least a third of their sum. So, with constants that now depend also on $\sigma^2,u_1,u_2,v$,
\begin{equation}\label{eq:leafrisk}
\risk\ge c\,\Bigl[(1-B\bar M_1)^2+B^2E(n)^2+B^2\,\E\sum_i\bar W_i^2\Bigr].
\end{equation}

\step{Small leaves.} There are $\eta\in(0,\frac1{16}]$ and $c>0$, depending on $d$, such that $E(n)\ge c\,(q/n)^\alpha$ for $q\le\eta n$. Indeed, take $\zeta$ with $\alpha<\zeta<\min(1,2(1-\sqrt{1-2s}))$. For $\zeta\in(0,2)$, $\rho(\zeta):=\E[(1-2s+2sU^2)U^{-\zeta}]=\frac{2(1-2s)}{2-\zeta}+\frac{4s}{4-\zeta}$ is increasing and equals $1$ at $2(1-\sqrt{1-2s})$ (for $d=2$ this point is $2$, and $1$ is the limit there), so $\rho=\rho(\zeta)<1$ for our choice. Let $g_k=(\frac{q+1}{k+1})^\zeta$. By concavity and \eqref{eq:binom}, $\E[(M+1)^{-\zeta}\mid U]\le((m+1)U)^{-\zeta}$, so $\sum_kP_{mk}(1-2s+2s\,a_{mk})g_k\le\rho\,g_m$. Also $p_m\le g_m$. Let $\Xi$ be the maximum of $D_2(m)/g_m$ over $q\le m\le n$, and suppose $\Xi>0$. By \eqref{eq:rec2}, $\Xi\le\rho\,\Xi+3$. Hence $D_2(n)\le C(\frac{q+1}{n+1})^\zeta\le C(q/n)^\zeta$. By Lemma~\ref{lem:D1} (ii), $D_1(n)\ge c(q/n)^\alpha$. As $\zeta>\alpha$ the claim follows for small $\eta$.

\emph{Noise.} Let $z=q/n\le\eta$. Follow the path of $x$ until the first $l$ with $V_l\le8z$. Since $8z\le\frac12$, $l\ge1$. By the lack of memory of $-\ln R$, $V_l\ge4z$ with probability $1-e^{-2\ln2}=\frac34$. Then $N_l$ is binomial with mean $\nu\ge4q$, and Chebyshev's inequality gives $\P(N_l<q)\le\frac\nu{(\nu-q)^2}\le\frac4{9q}\le\frac49$. If $N_l\ge q$, the final cell is inside $v_l$, so all observations used are in a common cell with $x$, of volume at most $8z$, and $\prod_j|x_j-x_{ij}|\le8z$. So the condition of Lemma~\ref{lem:noise} holds with $h=8z$ and $m_0=\frac34\cdot\frac59$, for each tree and hence for the average. Since $\frac1{8z}\le n$, $\E\sum_i\bar W_i^2\ge\frac c{\Lambda_nz}$.

If $|B|\le\frac12$, the first term of \eqref{eq:leafrisk} is at least $c$. If $|B|>\frac12$, then $\risk\ge c(z^{2\alpha}+\frac1{\Lambda_nz})\ge c\,\Lambda_n^{-a}$, as in the proof of Theorem~\ref{thm:leaf} (c).

\step{Large leaves.} Let $q\ge\eta n$. We show $\bar M_1\le CE(n)$. By \eqref{eq:rec}, $I_m=1-D_1(m)$ satisfies $I_m=sS_m+\sum_{k=q}^mP_{mk}(1-s+s\,a_{mk})I_k$. For $q\le m\le n$ the coefficients add up to at most $1-p_m$, and $p_m\ge\frac{q^2}{6m^2}\ge\frac{\eta^2}6$. So $\max_{q\le m\le n}I_m\le6s\eta^{-2}\max_{q\le m\le n}S_m$. By \eqref{eq:sums}, and since $m\ge\eta n$, $S_m\le C\frac{(n-q)(n-q+1)(n-q+2)}{n^3}\le CT_n$. Hence $\bar M_1=I_n\le CsT_n\le CE(n)$. Now $1\le|1-B\bar M_1|+|B|\bar M_1\le|1-B\bar M_1|+C|B|E(n)$, so the first two terms of \eqref{eq:leafrisk} add up to at least $c$. This includes $q=n$, where $\bar M_1=E(n)=0$. \qed
\section{Tree ridges without correction: proof of Theorem~\ref{thm:ridge}}\label{app:network}

The prediction of a tree ridge is the mean of the responses under the exit law of a random walk. We locate the depth where the walk stops and compare the cost of stopping high with the cost of stopping low.

\subsection{The network}

Fix one tree with penalty $\lambda=\lambda_t$. Divide \eqref{eq:nodeform} by $\lambda$:
\[
\sum_i\frac{(y_i-z(x_i))^2}\lambda+\sum_{v\ne{\rm root}}\frac{(z_v-z_{{\rm pa}(v)})^2}{\omega(v)} .
\]
This is the energy of an electrical network. The edge above a node of depth $p$ has resistance $\omega_p$. Each observation is a terminal at potential $y_i$, attached to the end of its path by a resistance $\lambda$. A node without observations takes the value of its parent. Below a node of depth $p$ that isolates one observation, the infinite path is equivalent to one resistance $\sum_{k>p}\omega_k=\omega_p$. So the network is finite.

We write $v_l$, $N_l$, $R_l$ as in Appendix~\ref{app:path}. Let $\bar l$ be the last $l$ with $N_l\ge1$. Then $h_t(x)=z_{v_{\bar l}}$. So $w_i$ is the probability that the random walk of the network, started at $v_{\bar l}$, is absorbed at observation $i$. Let $p_i$ be the depth of the last cell that contains both $x$ and $x_i$, and
\[
Q_l=\sum_iw_i\ind{p_i\ge l},
\]
the probability of absorption inside $v_l$. It is nonincreasing in $l$, $Q_0=1$, and $Q_l=0$ for $l>\bar l$.

\begin{lemma}[Where the walk stops]\label{lem:stop}
Let $\Theta_p=\max(1,\lambda2^p)$ and $S=\min\{p\ge1:N_p<\Theta_p\}$.
\begin{enumerate}
\item[(a)] For $1\le l\le S$, $1-Q_l\le(2/3)^{S-l}$.
\item[(b)] For $S\le l\le\bar l$, $Q_l\le\min\bigl(1,\ 6\frac{N_l}{N_S}+2^{-(l-S)}\bigr)$.
\end{enumerate}
\end{lemma}

\begin{proof}
Above depth $S$ the observations below a node conduct at least half as well as the edge above it. From depth $S$ on they conduct worse than that edge. Let $\varrho_p=\lambda/(N_p\omega_p)=\lambda2^p/N_p$. For $1\le p<S$, $N_p\ge1$ and $\varrho_p\le1$. If $N_S\ge1$, then $\Theta_S>1$ and $\varrho_S>1$. Let $C_l$ be the conductance from $v_l$ to the observations through its own subtree, and $C_l'$ the conductance to the observations outside $v_l$. The walk started at $v_l$ reaches $v_{l-1}$ before absorption inside $v_l$ with probability $\theta_l=\frac1{1+\omega_lC_l}$.

(a) The case $l=S$ is trivial. Let $l<S$, so $\bar l\ge S-1$. By Thomson's principle, the energy of any unit flow bounds a resistance from above. Send a flow from $v_k$ that is uniform on its $N_k$ observations. This gives $\frac1{C_k}\le\frac\lambda{N_k}+\sum_{i>k}\omega_i=\frac\lambda{N_k}+\omega_k$. So $\omega_kC_k\ge\frac1{1+\varrho_k}\ge\frac12$ and $\theta_k\le\frac23$ for $1\le k<S$. To leave $v_l$ the walk must climb every edge between $v_{\bar l}$ and $v_{l-1}$. So $1-Q_l\le\prod_{k=l}^{\bar l}\theta_k\le(2/3)^{S-l}$.

(b) Here $N_S\ge1$. The walk is absorbed outside $v_l$ if it climbs to $v_l$ and then leaves from there, so $1-Q_l=\frac{C_l'}{C_l+C_l'}\prod_{k=l+1}^{\bar l}\theta_k$ and $Q_l\le\frac{C_l}{C_l+C'_l}+\sum_{k>l}(1-\theta_k)$. As $C_k\le N_k/\lambda$, the sum is at most $\sum_{k>l}\frac{\omega_kN_k}\lambda\le\frac{\omega_lN_l}\lambda=\frac1{\varrho_l}\le\frac{2^{-(l-S)}}{\varrho_S}\le2^{-(l-S)}$. For the first term let $\Sigma=N_{S-1}$. If $N_l>\Sigma/2$, then $Q_l\le1\le2N_l/N_S$. Otherwise send a unit flow from $v_l$ up to $v_{S-1}$ and then uniformly to the $\Sigma-N_l$ observations of $v_{S-1}$ outside $v_l$. The edges going up have resistances $\omega_S,\dots,\omega_l$, and the edges going down cost at most $\sum_{k\ge S}\omega_k$. So $\frac1{C'_l}\le\frac\lambda{\Sigma-N_l}+4\omega_S$ and
\[
\frac{C_l}{C_l+C'_l}\le\frac{N_l}{\lambda C'_l}\le\frac{2N_l}\Sigma+\frac{4\omega_SN_l}\lambda=\frac{2N_l}\Sigma+\frac{4N_l}{N_S\varrho_S}\le\frac{6N_l}{N_S}.\qedhere
\]
\end{proof}

Let $\mathcal G_l$ be generated by $R_1,\dots,R_l,N_1,\dots,N_l$. Then $S$ is a stopping time, $\E S<\infty$, and $R_{l+1}$ has density $2r$ given $\mathcal G_l$. Since $\E[N_l\mid\mathcal G_S]=N_S(2/3)^{l-S}$, Lemma~\ref{lem:stop} (b) gives
\begin{equation}\label{eq:after}
\E\sum_{l>S}Q_l\le12+1=13 .
\end{equation}

\begin{lemma}\label{lem:renewal}
There is an absolute constant $C$ such that, for every $F\ge0$ on $(0,1)$ with $\norm F^2=\int_0^1F(r)^2\,2r\,dr<\infty$, $\E\sum_{2\le l\le S}(2/3)^{S-l}F(R_l)\le C\norm F$, for all $n$ and $\lambda$.
\end{lemma}

\begin{proof}
The logarithm of $N_p/\Theta_p$ decreases steadily, so there are few steps just before $S$. For $1\le p<S$ let $H_p=\ln(N_p/\Theta_p)\ge0$. It is nonincreasing in $p$.

\emph{Visits.} Let $N_p\ge1$. With probability $\frac1{4e^2}$, $R_{p+1}\le\frac1{2e}$, and then Markov's inequality gives $N_{p+1}\le N_p/e$ with probability at least $\frac12$. In that case $H$ falls by at least $1$ or $S$ is reached. So the mean number of $p<S$ with $H_p\in[j,j+1)$ is at most $8e^2$, for each integer $j\ge0$.

\emph{Time left.} We show that $\E[(2/3)^{2(S-p-1)}\mid\mathcal G_p]\le5e^{-H_p/5}$ on $\{p<S\}$. Write $H=H_p$. If $H<4$ the right side exceeds $1$. Let $H\ge4$ and let $k\ge1$ be the integer part of $H/4$. The left side is at most $(4/9)^k+\P(S\le p+k\mid\mathcal G_p)$. If $S\le p+k$, then $N_{p+k}\le N_S<\Theta_S\le2^k\Theta_p=yN_p$ with $y=2^ke^{-H}$, and $yN_p\ge1$. Let $\Pi=R_{p+1}\cdots R_{p+k}$, a product of $k$ independent copies of $R$. Given $\mathcal G_p$ and $\Pi$, $N_{p+k}$ is binomial $(N_p,\Pi)$. Since $\E R^{-1}=2$, $\P(\Pi<\sqrt y)\le2^k\sqrt y$. If $y\le\frac1{16}$ and $\Pi\ge\sqrt y$, then $\Pi\ge4y$, and Chebyshev's inequality gives $\P(N_{p+k}<yN_p\mid\Pi)\le\frac{16}{9N_p\Pi}\le\frac{16}9\sqrt y$, because $N_p\sqrt y\ge1/\sqrt y$. So $\P(S\le p+k\mid\mathcal G_p)\le2\cdot2^k\sqrt y$, which is trivial if $y>\frac1{16}$. This is $2\cdot2^{3k/2}e^{-H/2}\le2e^{-0.24H}$. Finally $(4/9)^k\le\frac94e^{-0.2H}$.

\emph{Sum.} By the conditional Cauchy--Schwarz inequality, on $\{S\ge l\}\in\mathcal G_{l-1}$, $\E[(2/3)^{S-l}F(R_l)\mid\mathcal G_{l-1}]\le\sqrt5\,e^{-H_{l-1}/10}\norm F$. Summing over $l$ and over the windows of $H_{l-1}$ gives at most $8e^2\sqrt5\sum_{j\ge0}e^{-j/10}\norm F$.
\end{proof}

\subsection{Bias}

Let $\varphi(r)=1-\frac1d+\frac{r^2}d$. Since $R^2$ is uniform on $[0,1]$,
\begin{equation}\label{eq:gammaid}
\E\ln\varphi(R)=\int_0^1\ln\Bigl(1-\frac{1-u}d\Bigr)du=-1-(d-1)\ln\Bigl(1-\frac1d\Bigr)=-\frac\gamma2 .
\end{equation}
Also $\E\ln R=-\frac12$. So $\chi_l=\ln\varphi(R_l)-\gamma\ln R_l$ is centred. It is at least $\ln(1-\frac1d)$, and its positive part is at most $\gamma|\ln R_l|$.

\step{Step 1. Two consequences.} First,
\begin{equation}\label{eq:cons1}
\E\sum_{l\ge2}Q_l\chi_l\ge-C .
\end{equation}
Indeed, for $l\le S$ write $Q_l\chi_l\ge\chi_l-(1-Q_l)\gamma|\ln R_l|$. By Wald's identity $\E\sum_{2\le l\le S}\chi_l=0$. Lemma~\ref{lem:stop} (a) and Lemma~\ref{lem:renewal} with $F=|\ln r|$ bound the second part, and \eqref{eq:after} the terms with $l>S$. Second,
\begin{equation}\label{eq:cons2}
\E\sum_iw_i\,|\ln(1-R_{p_i+2})|\le C .
\end{equation}
With $F(r)=|\ln(1-r)|$, for which $\E F(R)=\frac32$ and $\norm F<\infty$, the left side is $\E\sum_{l\ge0}(Q_l-Q_{l+1})F(R_{l+2})$. If $l+2\le S$, the factor is at most $1-Q_{l+1}\le(2/3)^{S-l-2}$, and Lemma~\ref{lem:renewal} applies. If $l+2=S+1$, the factor is at most $1$ and $R_{S+1}$ is independent of $\mathcal G_S$. If $l\ge S$, the factor is at most the bound of Lemma~\ref{lem:stop} (b), which is $\mathcal G_l$-measurable and so independent of $R_{l+2}$. By \eqref{eq:after}, the total of the terms with $l\ge S-1$ is at most $(1+1+13)\cdot\frac32$.

\step{Step 2. Cost of one observation.} Fix the abstract tree and the routes. By (P4), $\xi_j=\sum_{l\ge1}\delta_l^j$ with $\delta_l^j=\pm\frac12(1-R_l)L_{l-1,j}$ if $J_l=j$, and $\delta_l^j=0$ otherwise. For observation $i$ with $p=p_i$, the steps of $x$ and $x_i$ coincide up to $l=p$. At $l=p+1$ the two cells are siblings, so the steps have opposite signs. After that the signs are independent. Taking the expectation over the signs,
\[
\E[(\xi_j-\xi_{ij})\,\xi_j]\ge\E(\delta_{p+2}^j)^2,\qquad\E[(\xi_j-\xi_{ij})\,\xi_{j'}]=0\quad(j\ne j').
\]
Now average over the axes. The axis $J_{p+2}$ is uniform and independent of the previous ones. The first cut contributes a factor at least $R_1^2$, and each later one $\varphi(R_l)$ on average, with $\varphi(R_{p+1})\ge1-\frac1d$. So, with $\bar f=f-\E f(x)$ and conditionally on the abstract tree and the routes,
\[
\E\Bigl[\bar f(x)\sum_iw_i(f(x)-f(x_i))\Bigr]\ge\frac{\norm\beta^2}{4d}\Bigl(1-\frac1d\Bigr)\sum_iw_i\,R_1^2\prod_{2\le l\le p_i}\varphi(R_l)\,(1-R_{p_i+2})^2 .
\]

\step{Step 3. Jensen's inequality.} Let $s_i=-\ln{\rm vol}(v_{p_i})=-\sum_{l\le p_i}\ln R_l$ and $m_t=\E\sum_iw_is_i$, which is finite. The weights $w_i$ form a probability, so by convexity of the exponential
\[
\E\sum_iw_iR_1^2\prod_{2\le l\le p_i}\varphi(R_l)(1-R_{p_i+2})^2\ge\exp\Bigl(-1+\E\sum_{l\ge2}Q_l\ln\varphi(R_l)+2\,\E\sum_iw_i\ln(1-R_{p_i+2})\Bigr).
\]
Since $\ln\varphi(R_l)=\chi_l+\gamma\ln R_l$ and $-\E\sum_{l\ge2}Q_l\ln R_l\le m_t$, \eqref{eq:cons1} and \eqref{eq:cons2} show that the exponent is at least $-\gamma m_t-C$.

Average over the trees, with $\bar W_i=\frac1K\sum_tw_i^t$ and $\bar m=\frac1K\sum_tm_t$. By convexity the same bound holds with $\bar m$. As $\E\bar f(x)^2=\norm\beta^2/12$, Cauchy--Schwarz gives
\begin{equation}\label{eq:biasnet}
\E\Bigl(\sum_i\bar W_if(x_i)-f(x)\Bigr)^2\ge c\,\norm\beta^2e^{-2\gamma\bar m} .
\end{equation}

\subsection{Noise and conclusion}

Let $\mathcal Q=\E\sum_i\bar W_i^2$. For an integer $k\ge0$ let $\varpi_k=\frac1K\sum_t\E\sum_iw_i^t\ind{k\le s_i^t<k+1}$, so $\sum_k\varpi_k=1$ and $\bar m\le\sum_k(k+1)\varpi_k$. If $s_i^t\ge k$, then $x$ and $x_i$ are in a cell of volume at most $e^{-k}$, so $\prod_j|x_j-x_{ij}|\le e^{-k}$. This event does not depend on $t$. As in Lemma~\ref{lem:noise},
\[
\varpi_k^2\le X\,e^{-k}(1+k)^{d-1},\qquad X=2^dn\,\mathcal Q\ge1,
\]
where $X\ge1$ because $\mathcal Q\ge\frac1n$. Let $\Psi(r)=e^r(1+r)^{-(d-1)}$ and choose $r\ge0$ with $\Psi(r)=X$. For $k\ge r$, $\frac{1+k}{1+r}\le1+k-r$, so $\varpi_k\le e^{-(k-r)/2}(1+k-r)^{(d-1)/2}$. Hence $\bar m\le1+r+\sum_{k>r}(k-r)\varpi_k\le r+C$.

With \eqref{eq:riskdec} for $A=0$, $B=1$, and \eqref{eq:biasnet}, there are $c_1,c_2>0$ depending on $d,\sigma^2,\beta$ with
\[
\E(\hb(x)-f(x))^2\ge c_1e^{-2\gamma r}+c_2\frac{\Psi(r)}n .
\]
Let $r_0=\frac{\ln\Lambda_n}{1+2\gamma}$, so $e^{-2\gamma r_0}=\Lambda_n^{-a^*}$. If $r\le r_0$ the first term is at least $c_1\Lambda_n^{-a^*}$. If $r>r_0$, then $\Psi(r)\ge c\Psi(r_0)$, because $e^{u}(1+u)^{-(d-1)}$ is bounded below for $u\ge0$. And $1+r_0\le d(1+\ln n)$, so $\frac{\Psi(r_0)}n\ge c\frac{e^{r_0}}{\Lambda_n}=c\,\Lambda_n^{-a^*}$. All constants are uniform in $n\ge1$, $K\ge1$ and $\lambda$. \qed
\section{Main result: proof of Theorem~\ref{thm:main}}\label{app:main}

We must show that, once $n$ is large and whatever the penalty, one tree ridge loses a larger share of the interaction than of the two main effects on average, by the right amount. Sections~\ref{sec:haar} to~\ref{sec:large} study one tree with a fixed root axis and one penalty $\lambda>0$. We write
\[
s=\lambda/n .
\]
Constants depend only on $d$ and are uniform in the root axis, unless we say otherwise. Section~\ref{sec:assembly} combines the trees.

For a function $g$ let $Hg(x)=\sum_iw_i(x)g(x_i)$ be the prediction of the tree ridge for the responses $g(x_i)$. For $i\in\{1,2,12\}$ let
\[
M_i=\E[e_i(x)\,He_i(x)],\qquad d_i=1-M_i,\qquad \mathcal D=\tfrac12(M_1+M_2)-M_{12}=d_{12}-\tfrac12(d_1+d_2).
\]
The function $G_*$ of \eqref{eq:Gstar} equals $\frac{e_1}{2b_1}+\frac{e_2}{2b_2}-\frac{e_{12}}{b_{12}}$. It is orthogonal to $1$ and to $f$, and \eqref{eq:parity} gives $\E[G_*(x)Hf(x)]=\mathcal D$.

\subsection{Splitting the losses along the tree}\label{sec:haar}

Let $v$ be a node with volume $V=V(v)$, sides $L_j(v)$, cut axis $J(v)$, and children $v',v''$ of proportions $p$ and $1-p$, where $v'$ is the marked child of Appendix~\ref{app:path}. Put $r=p(1-p)$ and
\[
\psi_v=(1-p)\one_{v'}-p\one_{v''} .
\]
The marking does not depend on the orientation, so neither does $\psi_v$ as a function on the abstract tree. This function has mean zero and $\norm{\psi_v}^2=Vr$. Its \emph{gain} is
\begin{equation}\label{eq:gain}
g_v=\frac{\ip{\psi_v}{H\psi_v}}{Vr},
\end{equation}
where the scalar product integrates over $x$, with the tree and the observations fixed. It is the mean of $H\psi_v$ on $v'$ minus its mean on $v''$. The responses $\psi_v(x_i)$ lie in an interval of length $1$, so $|g_v|\le1$ by Lemma~\ref{lem:clip}.

\begin{lemma}[Losses as sums over nodes]\label{lem:haar}
Let $z_j(v)$ be the value of $e_j$ at the centre of $v$, and let $Z_j(v)$ be the mean of $z_j(v)^2$ over the orientations. If $R_i,J_i,L_{i,j}$ describe the path to $v$, a node of depth $l$, then
\begin{equation}\label{eq:Z}
Z_j(v)=3\sum_{i\le l,\,J_i=j}L_{i-1,j}^2(1-R_i)^2 .
\end{equation}
Put $a_j(v)=3\,V(v)\,r(v)\,L_j(v)^2\,\ind{J(v)=j}$. Then, for $j\in\{1,2\}$,
\begin{equation}\label{eq:haar}
d_j=\E\sum_va_j(v)(1-g_v),\qquad d_{12}=\E\sum_v\bigl[a_1(v)Z_2(v)+a_2(v)Z_1(v)\bigr](1-g_v).
\end{equation}
The same formulas hold with $1-g_v$ replaced by $g_v$ and $d_i$ by $M_i$, and with $1-g_v$ replaced by $1$ and $d_i$ by $1$. In particular $0\le d_i\le2$ and $|M_i|\le1$.
\end{lemma}

\begin{proof}
Each function is the sum of the changes of its cell means along the path, and the orientation of the deeper of two cuts appears only once in their product. The mean of $e_j$ on $v$ is $z_j(v)$, and the mean of $e_{12}$ is $z_1(v)z_2(v)$. If $v$ cuts axis $j$, the centre moves on axis $j$ by $\pm\frac{1-p}2L_j$ for $v'$ and $\mp\frac p2L_j$ for $v''$. So the change of the cell mean of $e_j$ is $\pm\sqrt3\,L_j(v)\,\psi_v$. For $e_{12}$ and $j\in\{1,2\}$, it is this function times $z_{3-j}(v)$. A cut on another axis changes nothing. By (P4), $z_j(v)$ is a sum of independent centred terms $\pm\sqrt3L_{i-1,j}(1-R_i)$, which gives \eqref{eq:Z}.

Let $e^{(l)}$ be the function equal, on each cell of depth $l$, to the mean of $e\in\{e_1,e_2,e_{12}\}$ on it. It is the sum of the changes at the nodes of depth less than $l$. Expand $\ip{e^{(l)}}{He^{(l)}}$ as a double sum over nodes $v,u$. By Lemma~\ref{lem:clip} and (P1), $\ip{\psi_v}{H\psi_u}$ depends only on the abstract tree and the routes. Let $v\ne u$ and let $v$ be at least as deep as $u$. Since $v'$ is the marked child, the orientation of $v$ appears only as a factor $\pm1$ in the coefficient of $\psi_v$. It appears neither in the centre of $v$, which depends on the ancestors of $v$, nor in the coefficient of $\psi_u$. So the expectation of this term is zero. The diagonal terms give
\[
\E\ip{e_j^{(l)}}{He_j^{(l)}}=\E\sum_{p(v)<l}a_j(v)g_v,\qquad
\E\ip{e_{12}^{(l)}}{He_{12}^{(l)}}=\E\sum_{p(v)<l}[a_1(v)Z_2(v)+a_2(v)Z_1(v)]g_v .
\]
As $l\to\infty$, $e^{(l)}$ is bounded by $3$ and converges to $e$ at $x$ and at every observation, almost surely, since all sides tend to zero. By dominated convergence the left sides tend to $M_j$ and $M_{12}$. The same computation with the identity in place of $H$ gives the sums with $g_v$ replaced by $1$, whose limits are $\norm e^2=1$. As $|g_v|\le1$, all series converge absolutely, and \eqref{eq:haar} follows by subtraction.
\end{proof}

Given the tree and the observations, a node $v$ of depth $l$ is on the path of $x$ with probability $V(v)$. So sums over nodes are expectations along the path: for $\Phi\ge0$ that can depend on the tree and the observations, but not on $x$,
\begin{equation}\label{eq:pathsum}
\E\sum_{p(v)=l}V(v)\,\Phi(v)=\E\,\Phi(v_l).
\end{equation}

\subsection{Influence of the outside}

Let $v$ be a node of depth $p\ge1$ that contains $m$ observations. Impose the value $1$ at the parent of $v$ and the response $0$ at all observations of $v$. Let $\mathcal I_v(x)$ be the resulting prediction at $x\in v$. If $m=0$, $\mathcal I_v=1$. By linearity, the prediction of the full tree at $x\in v$ is
\begin{equation}\label{eq:split}
h(x)=\mathcal I_v(x)\,z_{{\rm pa}(v)}+\sum_{x_i\in v}w_i'(x)y_i,\qquad w'_i(x)\ge0,\quad \mathcal I_v(x)+\sum_{x_i\in v}w'_i(x)=1 .
\end{equation}
So the total weight of the observations outside $v$ is at most $\mathcal I_v(x)$.

\begin{lemma}[Influence of the parent]\label{lem:influence}
Let the tree be fixed, and let $x$ and the $m$ observations of $v$ be independent and uniform in $v$. Then
\[
\E\,\mathcal I_v(x)\le\min\Bigl(1,\frac{\lambda/\omega_p+2}{m+1}\Bigr).
\]
\end{lemma}

\begin{proof}
At the observations themselves the total influence is bounded by the node equation, and a new point is like one more observation. The values lie in $[0,1]$. The node equation \eqref{eq:nodeeq} at $v$, with parent value $1$ and zero responses, reads $1-z_v=\frac{\omega_p}\lambda\sum_{x_i\in v}\mathcal I_v(x_i)$. So $\sum_{x_i\in v}\mathcal I_v(x_i)\le\lambda/\omega_p$.

Add $x$ to the observations of $v$, with response $0$, and let $\mathcal I_v^+$ be the new influence. Then $\sum_{x_i\in v}\mathcal I_v^+(x_i)+\mathcal I_v^+(x)\le\lambda/\omega_p$ and, by exchangeability, $\E \mathcal I_v^+(x)\le\frac{\lambda/\omega_p}{m+1}$. Let $\phi_v(x)$ be the vector of the local features $\sqrt{\omega(u)}\,\ind{x\in u}$, $u\subseteq v$, with $\norm{\phi_v(x)}^2=\sum_{k\ge p}\omega_k=2\omega_p$. The local problem is a ridge regression with offset $1$. The update formula for one added observation with response $0$ gives $\mathcal I_v^+(x)=\frac{\mathcal I_v(x)}{1+\kappa}$, with $\kappa=\phi_v(x)^\top\bigl(\lambda I+\sum_{x_i\in v}\phi_v(x_i)\phi_v(x_i)^\top\bigr)^{-1}\phi_v(x)\le\frac{2\omega_p}\lambda$. So $\E \mathcal I_v(x)\le(1+\frac{2\omega_p}\lambda)\frac{\lambda/\omega_p}{m+1}$.
\end{proof}

\subsection{Small penalties: the size of the main losses}\label{sec:small1}

Let $\varphi(r)=1-\frac1d+\frac{r^2}d$, and let $R$ have density $2r$ on $(0,1)$.

\begin{lemma}\label{lem:roots}
For $\iota\in\{0,1\}$ there is a unique $\zeta_\iota\in(0,1)$ with $\E[\varphi(R)(2^\iota/R)^{\zeta_\iota}]=1$. One has $\zeta_0=\alpha$. Write $\beta=\zeta_1$. Then $\beta<\alpha\le\gamma$ and $\beta(1+2\ln2)\le\gamma$.
\end{lemma}

\begin{proof}
For $0\le\zeta<2$ the expectation is $2^{\iota\zeta}\bigl[\frac{2(1-1/d)}{2-\zeta}+\frac{2/d}{4-\zeta}\bigr]$. It increases with $\zeta$ and with $\iota$, and is $1-\frac1{2d}<1$ at $\zeta=0$. For $\iota=0$ it equals $1$ at $\alpha<1$, by \eqref{eq:alpha}. So $0<\beta<\alpha$. Jensen's inequality and \eqref{eq:gammaid} give $0\ge\E\ln\varphi(R)+\zeta_\iota(\iota\ln2-\E\ln R)=-\frac\gamma2+\zeta_\iota(\iota\ln2+\frac12)$.
\end{proof}

\begin{lemma}[Size of the main losses]\label{lem:size}
There are $c,C>0$ such that for $n\ge1$, $0<s\le1$ and $j\in\{1,2\}$,
\[
c\,(n^{-\alpha}+s^\beta)\le d_j\le C\,(n^{-\alpha}+s^\beta).
\]
\end{lemma}

\begin{proof}
A main effect is lost below the depth where a cell runs out of observations, or where the penalty takes over. Changing the law of the path turns squared sides into powers of the scale at that depth.

\emph{Upper bound for one node.} Let $v$ be a node of depth $l$ with children $v',v''$ of proportions $p,1-p$. For the responses $\psi_v(x_i)$, which are constant on the observations of $v'$, \eqref{eq:split} at $v'$ gives $0\le(1-p)-H\psi_v(x)=\mathcal I_{v'}(x)\,(1-p-z_v)\le \mathcal I_{v'}(x)$ for $x\in v'$. The same holds on $v''$. So $1-g_v$ is at most the sum of the means of $\mathcal I_{v'}$ on $v'$ and of $\mathcal I_{v''}$ on $v''$. By Lemma~\ref{lem:influence} and \eqref{eq:binom}, its expectation given the tree is at most $\min(1,\frac Xp)+\min(1,\frac X{1-p})$, up to a constant factor, with $X=\frac{1+\lambda2^l}{nV}$. As $p\min(1,\frac Xp)\le\min(1,X)$, multiplying by $3p(1-p)$ gives at most $C\min(1,X)$. Now sum with \eqref{eq:haar} and \eqref{eq:pathsum}:
\begin{equation}\label{eq:upper1}
d_j\le C\sum_{\iota=0,1}\sum_{l\ge0}\E\bigl[L_{l,j}^2\min(1,\nu_\iota e^{S_l^\iota})\bigr],\qquad \nu_0=\tfrac1n,\quad\nu_1=s,\quad S_l^\iota=\ln(2^{\iota l}/V_l).
\end{equation}

\emph{Change of law.} Fix $j$ and $\iota$ and write $\zeta=\zeta_\iota$. For each cut $i\ge2$, multiply the law of $(J_i,R_i)$ by $R_i^{2\cdot\ind{J_i=j}}(2^\iota/R_i)^\zeta$. By Lemma~\ref{lem:roots} this is a probability. For $i=1$, where $J_1$ is fixed, divide the same factor by its mean $C_{\iota,j}$, which is between two positive constants. Let $\Qq_\iota=\Qq_{\iota,j}$ be the law obtained. The cuts are independent under $\Qq_\iota$, and for each nonnegative function $\Phi$ of the first $l\ge1$ cuts,
\begin{equation}\label{eq:tilt}
\E[L_{l,j}^2\,\Phi]=C_{\iota,j}\,\E_{\Qq_\iota}[e^{-\zeta S_l^\iota}\,\Phi].
\end{equation}
This extends to finite stopping times $l\ge1$ by summation. Under $\Qq_\iota$ the increments of $S^\iota$ are $\iota\ln2$ plus an exponential variable, of rate $4-\zeta$ if $J_i=j$ and $2-\zeta$ if not.

\emph{Upper bound.} Let $u=\ln(1/\nu_\iota)\ge0$. By \eqref{eq:tilt}, for $l\ge1$ the term of \eqref{eq:upper1} is $C_{\iota,j}\nu_\iota^\zeta\,\E_{\Qq_\iota}\Upsilon(S_l^\iota-u)$, with $\Upsilon(y)=e^{(1-\zeta)y}$ for $y\le0$ and $\Upsilon(y)=e^{-\zeta y}$ for $y>0$. The mean number of $l\ge1$ with $S_l^\iota$ in a given interval of length $1$ is bounded. Indeed, after the first visit, the probability of $k$ more visits is at most $e\,\theta^k$, where $\theta<1$ is the mean of the exponential of minus one increment. Since $0<\zeta<1$, the suprema of $\Upsilon$ on the intervals $[k,k+1]$, $k\in\mathbb Z$, have a finite sum. So the sum over $l\ge1$ is at most $C\nu_\iota^\zeta$. The term $l=0$ is $\nu_\iota\le\nu_\iota^\zeta$. This gives the upper bound.

\emph{Lower bound.} Let $\epsilon=\frac1{16}$ and let $l^*$ be the first $l$ with $S_l^\iota\ge\ln\frac1{\epsilon\nu_\iota}$. It is finite, and $l^*\ge1$ as $\nu_\iota\le1$. By (P2), the cut of $v=v_{l^*}$ is independent of the path before, with uniform axis and uniform proportion. We show that $\E[g_v\mid\text{path, cut}]\le3\epsilon$.
\begin{itemize}
\item If $\iota=0$, then $nV(v)\le\epsilon$. If $v$ is empty, all responses $\psi_v(x_i)$ are zero and $g_v=0$. So $\E g_v\le\P(v\text{ not empty})\le\epsilon$.
\item If $\iota=1$, then $nV(v)\le\epsilon\lambda2^{l^*}$. For responses that are the indicator of $m$ observations, the sum in \eqref{eq:nodeeq} is between $-m$ and $m$ at each node, because $\sum_ih(x_i)=m$ and $h\ge0$. The responses $\psi_v(x_i)$ are $(1-p)$ times the indicator of the observations of $v'$ minus $p$ times that of $v''$. So for them each such sum is at most $N(v)$ in absolute value, where $N(v)$ is the number of observations in $v$. By \eqref{eq:nodeeq}, $|z(x)-z_v|\le\sum_{k>l^*}\frac{\omega_k}\lambda N(v)=\frac{\omega_{l^*}}\lambda N(v)$ for $x\in v$. So $g_v\le\frac{2\omega_{l^*}}\lambda N(v)$, of mean $\frac{2\cdot2^{-l^*}nV(v)}\lambda\le2\epsilon$.
\end{itemize}
The nodes $v_{l^*}$ of all paths give nonnegative terms of \eqref{eq:haar}. Since $\int_0^13p(1-p)dp=\frac12$ and the axis is $j$ with probability $\frac1d$, $d_j\ge\frac{1-3\epsilon}{2d}\,\E L_{l^*,j}^2$. By \eqref{eq:tilt}, $\E L_{l^*,j}^2=C_{\iota,j}\E_{\Qq_\iota}e^{-\zeta S_{l^*}^\iota}$. Fix the past and the axis of the cut where $S^\iota$ crosses $\ln\frac1{\epsilon\nu_\iota}$. Its increment is $\iota\ln2$ plus an exponential variable of rate at least $2-\zeta$. If $\iota\ln2$ is enough to cross, the overshoot is at most $\iota\ln2$ plus this variable. If not, the overshoot has the law of this variable, by lack of memory. So it is at most $\iota\ln2+1$ with probability at least $1-e^{-(2-\zeta)}$. So $\E L_{l^*,j}^2\ge c\,\nu_\iota^\zeta$. Taking $\iota=0$ and $\iota=1$ gives the lower bound.
\end{proof}

\subsection{Small penalties: the interaction loses more}\label{sec:small2}

\begin{proposition}\label{prop:small}
There are $c,\delta\in(0,1]$ and $n_1$, depending only on $d$, such that for $n\ge n_1$ and $0<s\le\delta$, $\mathcal D\ge c\,(n^{-\alpha}+s^\beta)$.
\end{proposition}

\begin{proof}
A step of the interaction on axis $j$ carries the squared distance of its cell to the centre line of the other axis. We show that this factor has mean larger than $\frac12$, even when we weight by the loss. Write $\mathcal L=n^{-\alpha}+s^\beta$.

\step{Step 1. Refit below a fixed depth.} Fix $M\ge2$. In each cell $v$ of depth $M$ replace the prediction by the ridge fit on the observations of $v$, with a free constant at $v$ and the penalty $\lambda$ on the nodes strictly below $v$. In an empty cell, replace $Hg$ by $g$ itself. Let $\widetilde H$ be the result, and $\widetilde M_i$, $\widetilde d_i$ the corresponding quantities. Let the responses be bounded by $C'$. In a nonempty $v$, let $\tilde z$ be the free constant. If the value $\tilde z$ is imposed at the parent of $v$, the local solution stays optimal, because the edge into $v$ then costs nothing. So \eqref{eq:split} holds for $\widetilde H$ with $\tilde z$ in place of $z_{{\rm pa}(v)}$, and the two predictions at $x\in v$ differ by $|z_{{\rm pa}(v)}-\tilde z|\,\mathcal I_v(x)\le2C'\mathcal I_v(x)$. In an empty cell $\mathcal I_v=1$ and the same bound holds. By Lemma~\ref{lem:influence}, \eqref{eq:binom} and $\E V_M^{-1}=2^M$,
\begin{equation}\label{eq:frozen}
|d_i-\widetilde d_i|\le C\,\E\min\Bigl(1,\frac{1+\lambda2^M}{nV_M}\Bigr)\le C_M(n^{-1}+s),\qquad i\in\{1,2,12\}.
\end{equation}

\step{Step 2. Exact formulas.} Let $v=v_M$, with centre values $z_j=z_j(v)$ and sides $L_j=L_{M,j}$. For $x\in v$, $e_j(x)=z_j+L_je_j^{\rm loc}(x)$, where $e_j^{\rm loc}$ is the function $e_j$ for the coordinates rescaled to $v$. The tree below $v$ is a fresh tree with a uniform root axis. Its nodes of local depth $k$ have weight $2^{-M}\omega_k$, so the local fit is a tree ridge with penalty $\lambda2^M$. Let $\ell(V)$ and $\ell_{12}(V)$ be the mean local losses of a main effect and of the interaction when $V_M=V$, that is, averaged over a $\Bin(n,V)$ number of observations, with loss $0$ in an empty cell. By symmetry $\ell$ does not depend on the axis. Both are nonnegative by Lemma~\ref{lem:haar}. The operator $I-\widetilde H$ kills constants on $v$, and terms with different parities vanish by reflection inside $v$. So
\begin{equation}\label{eq:exact}
\begin{aligned}
\widetilde d_j&=\E[L_{M,j}^2\,\ell(V_M)],\\
\widetilde d_{12}&=\sum_{j=1,2}\E[L_{M,j}^2\,Z_{3-j}(v_M)\,\ell(V_M)]+\E[L_{M,1}^2L_{M,2}^2\,\ell_{12}(V_M)].
\end{aligned}
\end{equation}
Moreover
\begin{equation}\label{eq:lbound}
\ell(V)\le C\bigl[(nV)^{-\alpha}+(s2^M/V)^\beta\bigr],
\end{equation}
with $C$ independent of $M$. Indeed, for $k\ge1$ observations the loss is at most $C[k^{-\alpha}+(\lambda2^M/k)^\beta]$, by Lemma~\ref{lem:size} if $\lambda2^M\le k$, and because it is at most $2$ otherwise. Now use $k\ge\frac{k+1}2$, the concavity of $y\mapsto y^\alpha$ and $y\mapsto y^\beta$, and \eqref{eq:binom}.

\step{Step 3. The order of the first cuts.} Fix $j\in\{1,2\}$ and $k=3-j$. The weight $L_{M,j}^2\ell(V_M)$ does not change when the pairs $(J_i,R_i)$, $2\le i\le M$, are permuted, and neither does their law. So in \eqref{eq:exact} we can replace $Z_k(v_M)$ by its mean $\bar Z_k$ over these permutations. Let $\bar Z_k'$ be the same mean for the cuts $2,\dots,M$ alone, starting from length $1$. By \eqref{eq:Z},
\begin{equation}\label{eq:rootcase}
\bar Z_k=3(1-R_1)^2+R_1^2\bar Z'_k\ \text{ if }J_1=k,\qquad\bar Z_k=\bar Z_k'\ \text{ otherwise.}
\end{equation}

\emph{Claim.} Under $\Qq_\iota$ of \eqref{eq:tilt}, $\iota=0,1$, the probability of $E_M=\{\bar Z_k'<\frac45\}$ tends to $0$ as $M\to\infty$. For a pair $(J,R)$ let $X=3\cdot\ind{J=k}(1-R)^2$ and $Y=1-\ind{J=k}(1-R^2)$. Then $\bar Z_k'$ is the mean over permutations of $\sum_hX_h\prod_{i<h}Y_i$. All terms are nonnegative, so $\bar Z_k'$ is at least the mean of the first $A$ terms, for any fixed $A$. The mean of the $h$-th term is the mean of $X_{i_h}Y_{i_1}\cdots Y_{i_{h-1}}$ over distinct indices $i_1,\dots,i_h$. Allowing repeated indices changes it by at most $\frac{C_A}{M-1}$, and gives the product of the empirical means of $X$ and $Y$. By the law of large numbers the mean of the first $A$ terms tends to $\sum_{h=1}^A\E_{\Qq_\iota}X\,(\E_{\Qq_\iota}Y)^{h-1}$, almost surely. As $A\to\infty$ this tends to $\frac{\E_{\Qq_\iota}X}{1-\E_{\Qq_\iota}Y}$. Since $k\ne j$, given $J=k$ the density of $R$ under $\Qq_\iota$ is $(2-\zeta)r^{1-\zeta}$, with $\zeta=\zeta_\iota$. Hence
\[
\frac{\E_{\Qq_\iota}X}{1-\E_{\Qq_\iota}Y}=\frac{3\,\E[(1-R)^2\mid J=k]}{\E[1-R^2\mid J=k]}=3\cdot\frac{2}{(3-\zeta)(4-\zeta)}\cdot\frac{4-\zeta}2=\frac3{3-\zeta}\ge1 .
\]
Choosing $A$ so that the limit exceeds $\frac9{10}$ proves the claim.

Outside $E_M$, \eqref{eq:rootcase} gives $\bar Z_k\ge\frac45$ if $J_1\ne k$, and $\bar Z_k\ge\min_r\{3(1-r)^2+\frac45r^2\}=\frac{12}{19}$ if $J_1=k$. So $\bar Z_k\ge\frac35$ in both cases.

\step{Step 4. Conclusion.} By \eqref{eq:lbound} and \eqref{eq:tilt}, applied with $\iota=0$ to the first term and $\iota=1$ to the second,
\[
\E[L_{M,j}^2\,\ell(V_M)\,\one_{E_M}]\le C\bigl[n^{-\alpha}\Qq_0(E_M)+s^\beta\Qq_1(E_M)\bigr]\le\epsilon_M\mathcal L,\qquad\epsilon_M\to0 .
\]
Here $\epsilon_M$ is a maximum over the finitely many root axes and $j\in\{1,2\}$. Drop the last term of \eqref{eq:exact}, which is nonnegative. Then $\widetilde d_{12}\ge\frac35(\widetilde d_1+\widetilde d_2)-2\epsilon_M\mathcal L$. With \eqref{eq:frozen},
\[
\mathcal D=d_{12}-\tfrac12(d_1+d_2)\ge\tfrac1{10}(d_1+d_2)-2\epsilon_M\mathcal L-C_M(n^{-1}+s).
\]
By Lemma~\ref{lem:size}, $d_1+d_2\ge c\mathcal L$. Choose $M$ so that $2\epsilon_M\le\frac c{40}$. Then, as $\alpha,\beta<1$, choose $n_1$ large and $\delta$ small so that $C_M(n^{-1}+s)\le\frac c{40}\mathcal L$.
\end{proof}
\subsection{Large penalties}\label{sec:large}

This section treats $s\ge\delta$, with $\delta$ from Proposition~\ref{prop:small}. The constants depend on $d$ and $\delta$, hence on $d$ only.

\begin{proposition}\label{prop:large}
There are $c,C>0$ and $n_2$, depending only on $d$, such that for $n\ge n_2$ and all $s\ge\delta$,
\[
\mathcal D\ge\frac cs\qquad\text{and}\qquad|M_1|\le\frac Cs .
\]
\end{proposition}

We first replace the observations by the uniform law. Fix the tree. For $g\in L^2([0,1]^d)$ let $H^\circ g=b+\sum_vw_v\sqrt{\omega(v)}\one_v$ be the minimiser of the population criterion
\[
\norm{g-b-\textstyle\sum_vw_v\sqrt{\omega(v)}\,\one_v}^2+s\norm w^2 .
\]
The features have a bounded norm, so the synthesis operator $w\mapsto\sum_vw_v\sqrt{\omega(v)}\one_v$ is bounded from $\ell^2$ to $L^2$. The minimiser exists and is unique. $H^\circ$ is self-adjoint, $0\preceq H^\circ\preceq I$, and
\begin{equation}\label{eq:mincost}
\min_{b,w}\Bigl\{\norm{g-b-\textstyle\sum_vw_v\sqrt{\omega(v)}\,\one_v}^2+s\norm w^2\Bigr\}=\norm g^2-\ip g{H^\circ g}.
\end{equation}
Let $g_v^\circ=\ip{\psi_v}{H^\circ\psi_v}/\norm{\psi_v}^2\in[0,1]$ and define $M_i^\circ$, $\mathcal D^\circ$ with $H^\circ$ in place of $H$. The proof of Lemma~\ref{lem:haar} applies. For almost every tree, the cells around almost every point shrink to this point (Appendix~\ref{app:path}). As $|e^{(l)}|\le3$, this gives $e^{(l)}\to e$ in $L^2$. Then $\ip{e^{(l)}}{H^\circ e^{(l)}}$ tends to $\ip e{H^\circ e}$, because $\norm{H^\circ}\le1$. These numbers are bounded by $9$, so their expectations converge too. So
\begin{equation}\label{eq:haarpop}
M_j^\circ=\E\sum_va_j(v)g_v^\circ,\qquad M_{12}^\circ=\E\sum_v[a_1(v)Z_2(v)+a_2(v)Z_1(v)]\,g_v^\circ .
\end{equation}
The gain $g_v^\circ$ depends only on the abstract tree and on $v$.

\subsubsection*{Two properties of a population gain}

By \eqref{eq:mincost}, $1-g_v^\circ$ is the minimal cost for the normalised target $\hat\psi_v=\psi_v/\sqrt{Vr}$. Let $\Phi(y)=\frac y{1+y}$.

\begin{lemma}[Bounds on a gain]\label{lem:gainbounds}
Let $v$ have depth $l$, volume $V$ and proportions $p,1-p$, and let $r=p(1-p)$ and $\varrho=V\omega_{l+1}/s$. Then $\Phi(2\varrho r)\le g_v^\circ\le\Phi(4\varrho r)$.
\end{lemma}

\begin{proof}
The upper bound uses that all useful features lie below $v$, the lower bound an explicit fit with $v$, its children and its grandchildren.

\emph{Upper bound.} Let $g=b+\sum_uw_u\sqrt{\omega(u)}\one_u$ and $y=\ip g{\hat\psi_v}$. Only nodes strictly below $v$ have $\ip{\one_u}{\hat\psi_v}\ne0$. For the two children, $\ip{\one_u}{\psi_v}=\pm Vr$, so the sum of $\ip{\one_u}{\hat\psi_v}^2$ is $2Vr$. From one depth to the next this sum does not increase, since $\hat\psi_v$ is constant on each child and cutting a volume does not increase the sum of squares. The weights are halved at each depth. So $\sum_u\omega(u)\ip{\one_u}{\hat\psi_v}^2\le4\omega_{l+1}Vr$, and Cauchy--Schwarz gives $s\norm w^2\ge\frac{y^2}{4\varrho r}$. Also $\norm{\hat\psi_v-g}^2\ge(1-y)^2$. Hence $1-g_v^\circ\ge\min_y\{(1-y)^2+\frac{y^2}{4\varrho r}\}=\frac1{1+4\varrho r}$.

\emph{Lower bound.} Write $\omega=\omega_{l+1}$. We build $\psi_v$ exactly. Give $v$ an increment $\theta$. Its weight is $2\omega$, so this costs $\frac{\theta^2}{2\omega}$ in $\norm w^2$, and nothing if $v$ is the root. To add a constant $b$ on a child of $v$, put $\frac45b$ on the child and $\frac15b$ on each of its two children, whose weight is $\omega/2$. This costs $\frac{16b^2}{25\omega}+2\cdot\frac{2b^2}{25\omega}=\frac{4b^2}{5\omega}$. The two children need $b=1-p-\theta$ and $b=-p-\theta$. So $\psi_v$ can be built with
\[
\omega\norm w^2\le\min_\theta\Bigl\{\frac{\theta^2}2+\frac45\bigl[(1-p-\theta)^2+(p+\theta)^2\bigr]\Bigr\}=\frac25+\frac{2(1-2p)^2}{21}\le\frac{52}{105}<\frac12 .
\]
For the target $\hat\psi_v$ use $y$ times this fit, divided by $\sqrt{Vr}$. The cost is at most $(1-y)^2+\frac{y^2}{2\varrho r}$, whose minimum is $\frac1{1+2\varrho r}$.
\end{proof}

\begin{lemma}[Monotonicity]\label{lem:mono}
Fix the abstract tree and a node $v$, and let $u$ be the proportion of the branch followed towards $v$ at one of its ancestors. If $u$ increases, the proportion of its sibling becoming $1-u$, and all other cuts stay fixed, then $g_v^\circ$ does not decrease.
\end{lemma}

\begin{proof}
The same fit, rescaled, costs no more in the new tree. Let $u<u'$. Let $\mathcal B$ be the branch that contains $v$, $\mathcal B'$ its sibling and $\mathcal B''$ the outside of their parent. The volumes inside $\mathcal B$ are multiplied by $u'/u$, those inside $\mathcal B'$ by $\frac{1-u'}{1-u}$, and those of $\mathcal B''$ do not change. So, at corresponding places, the normalised target is multiplied by $\theta=\sqrt{u/u'}\le1$. Take the optimal $(b,w)$ of the old problem and use $\theta b,\theta w$ in the new one. The residual is multiplied by $\theta$ everywhere. Its integrated square is multiplied by $\theta^2\frac{u'}u=1$ on $\mathcal B$, by $\theta^2\frac{1-u'}{1-u}\le1$ on $\mathcal B'$ and by $\theta^2\le1$ on $\mathcal B''$. The penalty is multiplied by $\theta^2$. So the minimal cost $1-g_v^\circ$ does not increase.
\end{proof}

\subsubsection*{Two random nodes}

By Lemma~\ref{lem:haar} the coefficients in \eqref{eq:haarpop} are nonnegative with total mass $1$. So $\frac12(M_1^\circ+M_2^\circ)$ and $M_{12}^\circ$ are the expected gains of two random nodes, in two random trees. We construct both on one probability space.

\paragraph{Five measures.} On $(0,1)$ consider
\[
\begin{aligned}
\mathsf K(du)&=2u\,du, & \mathsf F(du)&=2u^3\,du, & \mathsf O(du)&=2u(1-u^2)\,du,\\
\mathsf S(du)&=6u(1-u)^2\,du, & \mathsf T(dp)&=3p(1-p)\,dp .
\end{aligned}
\]
$\mathsf K$ is a probability. The other four have mass $\frac12$. We write $2\mathsf F$, $2\mathsf O$, $2\mathsf S$, $2\mathsf T$ for the corresponding probabilities. Two identities matter:
\begin{equation}\label{eq:measures}
\mathsf F(du)=u^2\,\mathsf K(du),\quad\mathsf F+\mathsf O=\mathsf K;\qquad\qquad\mathsf S(du)=3(1-u)^2\,\mathsf K(du).
\end{equation}
In general $\mathsf F+\mathsf S\ne\mathsf K$. So the branches followed in the two constructions below do not have the same law, and we have to couple them.

\paragraph{Marks.} Draw the axes $J_1,J_2,\dots$ of the successive cuts on a path: $J_1$ is the given root axis, the others are uniform and independent. Axes $1$ and $2$ start unmarked. At each cut whose axis is in $\{1,2\}$ and unmarked, toss a fair coin. On failure the axis stays unmarked. On success it is marked for ever. Let $\tau_1,\tau_2$ be the numbers of the cuts at which axes $1$ and $2$ are marked. They are finite almost surely, and different. If $J_1\notin\{1,2\}$, no coin is tossed at the root. Let $\mathcal J$ be uniform on $\{1,2\}$, independent of all this. The \emph{main node} is the node cut at time $\tau_{\mathcal J}$. The \emph{interaction node} is the node cut at time $\max(\tau_1,\tau_2)$. We call these the terminal cuts.

\paragraph{Proportions.} Given axes and coins, draw the proportions independently as follows. All paths follow the marked or unmarked child with a fair independent coin. All subtrees that hang off the path, and the two subtrees below the terminal node, are independent trees grown by the uniform rule.
\begin{itemize}
\item \emph{Main tree.} Before the terminal cut, the proportion of the branch followed has law $2\mathsf F$ at a cut with a failed coin, $2\mathsf O$ at a cut with a successful coin, and $\mathsf K$ at a cut without coin. At the terminal cut, $p$ has law $2\mathsf T$.
\item \emph{Interaction tree.} The same, except that at the first of the two successful coins the proportion of the branch followed has law $2\mathsf S$ instead of $2\mathsf O$.
\end{itemize}

\begin{lemma}[Marginal laws]\label{lem:marginals}
For every nonnegative measurable function $\Phi(\mathbb T,v)$ of the abstract tree and a node, the expectation of $\Phi$ at the main node is $\frac12\E\sum_v(a_1(v)+a_2(v))\Phi(\mathbb T,v)$, and at the interaction node it is $\E\sum_v[a_1(v)Z_2(v)+a_2(v)Z_1(v)]\Phi(\mathbb T,v)$. In particular the expected gains of the two nodes are $\frac12(M_1^\circ+M_2^\circ)$ and $M_{12}^\circ$.
\end{lemma}

\begin{proof}
We read each factor of $a_j$ and $Z_j$ as a change of the law of one proportion. By \eqref{eq:pathsum} and (P2), for a node of depth $l$ the factor $V(v)$ means that the node is reached by a path whose proportions have law $\mathsf K$, with fair choices of the child. The subtrees off the path, and those below $v$, are independent and have their ordinary law. The other factors of $a_j$ and $Z_j$ involve only the proportions along the path, the proportion $p$ of the cut of $v$, and the axes. So these subtrees keep their ordinary law.

\emph{Main node, given $\mathcal J=j$.} The remaining factor is $3p(1-p)\,L_j(v)^2\,\ind{J(v)=j}$. At each earlier cut on axis $j$ it gives $u^2$, so the measure is $\mathsf F$. This is a failed coin of probability $\frac12$ followed by the law $2\mathsf F$. The cut of $v$ is on axis $j$ and has measure $\mathsf T$: a successful coin, then $2\mathsf T$. At a cut on the other axis of $\{1,2\}$ the measure must be $\mathsf K$. In the construction, while this axis is unmarked, the law is $\frac12\cdot2\mathsf F+\frac12\cdot2\mathsf O=\mathsf K$, whatever happens at the other cuts, and after its mark it is $\mathsf K$. So, given the past, the proportion at each cut on this other axis has law $\mathsf K$, whatever the earlier coins. The joint law of these proportions is therefore a product of laws $\mathsf K$. They are independent of the coins and proportions of axis $j$ given the axes, and the coins of the other axis can be summed out. At a cut on an axis outside $\{1,2\}$ both laws are $\mathsf K$. This holds for the root as for any other cut, whatever its axis. Averaging over $\mathcal J$ gives the first claim.

\emph{Interaction node.} Expand $Z_k(v)$ by \eqref{eq:Z} in the term $a_j(v)Z_k(v)$, $k=3-j$. A term is given by the terminal cut, on axis $j$, and by one earlier cut $i$ on axis $k$. Its remaining factor is $3p(1-p)L_j(v)^2\cdot3L_{i-1,k}^2(1-R_i)^2$. Before cut $i$, each cut on axis $j$ or $k$ gives $u^2$, so $\mathsf F$: failed coins. At cut $i$ the measure is $3(1-u)^2\mathsf K=\mathsf S$: the first success, on axis $k$, then $2\mathsf S$. Between cut $i$ and the terminal cut, each cut on axis $j$ gives $\mathsf F$: failed coins. Each cut on axis $k$ or on an axis outside $\{1,2\}$ gives $\mathsf K$, and no coin is tossed there. At the terminal cut the measure is $\mathsf T$: the second success, on axis $j$, then $2\mathsf T$. So the sum over the terminal cut, over $i$ and over $(j,k)\in\{(1,2),(2,1)\}$ is the law of the interaction node.
\end{proof}

\paragraph{Coupling.} Use the same axes, coins and $\mathcal J$ for both trees, and the same terminal proportion $p$, which is allowed because $p$ has law $2\mathsf T$ and is independent of the rest in both constructions. Before the first success, use the same proportions, the same choices of child and the same subtrees off the path.

\emph{Case 1: $\mathcal J$ is marked second.} The two terminal cuts have the same number. At the first success the main tree uses $2\mathsf O$ and the interaction tree $2\mathsf S$. The ratio of densities is $\frac{\mathsf S(du)}{\mathsf O(du)}=\frac{3(1-u)}{1+u}$, which decreases in $u$. So $2\mathsf S$ is stochastically smaller than $2\mathsf O$. Draw both proportions from one common quantile, so that the one of the interaction tree is at most the one of the main tree. Everything else has the same law in both trees, also after this cut, and we use the same draws, off-path subtrees and subtrees below the terminal node included. The first success is at a strict ancestor of the terminal node, and the choice of the child there is shared. So the two abstract trees differ only by the cut at this ancestor, and the branch followed is smaller in the interaction tree. By Lemma~\ref{lem:mono}, the gain $g^\circ_{\rm main}$ of the main node is at least the gain $g^\circ_{\rm int}$ of the interaction node.

\emph{Case 2: $\mathcal J$ is marked first.} The main tree ends at the first success. Its two subtrees below the terminal node are drawn independently of the rest of the interaction tree. At the same position the interaction tree has a cell of the same depth and the same volume, since all cuts before are shared. It cuts this cell in its own way, with a followed proportion of law $2\mathsf S$, and its path goes on. So the interaction node is at least one level deeper, and its volume is at most that of the main node. Let $\varrho_{\rm main}$ and $\varrho_{\rm int}$ be the numbers $\varrho$ of Lemma~\ref{lem:gainbounds}. Since the weight $\omega_{l+1}$ is halved at each level, $\varrho_{\rm int}\le\frac12\varrho_{\rm main}$. The value $r=p(1-p)$ is common. By Lemma~\ref{lem:gainbounds},
\begin{equation}\label{eq:case2}
g^\circ_{\rm int}\le\Phi(4\varrho_{\rm int}r)\le\Phi(2\varrho_{\rm main}r)\le g^\circ_{\rm main}.
\end{equation}

So $g^\circ_{\rm int}\le g^\circ_{\rm main}$ always, and $\mathcal D^\circ=\E[g^\circ_{\rm main}-g^\circ_{\rm int}]\ge0$.

\paragraph{A strict gap.} Consider the event that $\mathcal J=1$, that no axis is marked at the root and $R_1\ge\frac12$, that the second cut is on axis $1$ and successful, that the proportion followed there in the interaction tree is at most $\frac12$, and that $p\in[\frac14,\frac34]$. Its probability is at least
\[
\frac12\cdot\frac{15}{32}\cdot\frac1d\cdot\frac12\cdot\frac{11}{16}\cdot\frac{11}{16}>0 .
\]
Here $\frac{15}{32}=\mathsf F([\frac12,1])$ is the value if the root axis is $1$ or $2$, and otherwise the factor is $\mathsf K([\frac12,1])=\frac34$. The last two factors are $2\mathsf S([0,\frac12])$ and $2\mathsf T([\frac14,\frac34])$. On this event we are in Case~2 and the main node has depth $1$, so $\varrho_{\rm main}=\frac{R_1}{4s}\in[\frac1{8s},\frac1{4s}]$. The interaction node is at least one level deeper and its volume is at most half of that of the main node, so $\varrho_{\rm int}\le\frac14\varrho_{\rm main}$. With $y=\varrho_{\rm main}r$ and $r\in[\frac3{16},\frac14]$, Lemma~\ref{lem:gainbounds} gives
\[
g^\circ_{\rm main}-g^\circ_{\rm int}\ge\Phi(2y)-\Phi(y)=\frac y{(1+y)(1+2y)}\ge\frac cs\qquad(s\ge\delta),
\]
because $\frac3{128s}\le y\le\frac1{16s}\le\frac1{16\delta}$. Hence
\begin{equation}\label{eq:Dpop}
\mathcal D^\circ\ge\frac cs\qquad(s\ge\delta).
\end{equation}

\subsubsection*{From the population to the sample}

An absolute error of order $n^{-1/2}$ would not be enough, since $\mathcal D^\circ$ is itself of order $1/s$ and $s$ can be arbitrarily large. The factor $1/s$ must be kept in the error.

\begin{proof}[Proof of Proposition~\ref{prop:large}]
Fix the tree and one target $g\in\{e_1,e_2,e_{12}\}$, so $|g|\le3$ and $\int g=0$. Let $\phi(x)=(\sqrt{\omega(v)}\,\ind{x\in v})_v$, with $\norm{\phi(x)}^2=1$. Let $\Sigma$ be the covariance operator of $\phi(x)$ and $b_g$ the covariance of $\phi(x)$ and $g(x)$, and let $\Sigma_n$, $b_n$ be their empirical versions with divisor $n$. After elimination of the intercept, the coefficients of $H^\circ g$ and $Hg$ are
\[
w^\circ=(\Sigma+sI)^{-1}b_g,\qquad w_n=(\Sigma_n+sI)^{-1}b_n .
\]
Since $(\Sigma+sI)w^\circ=b_g$,
\[
w_n-w^\circ=(\Sigma_n+sI)^{-1}\bigl[b_n-b_g+(\Sigma-\Sigma_n)w^\circ\bigr],\qquad\norm{w^\circ}\le\frac Cs,\quad\norm{w_n}\le\frac Cs .
\]
For a square-integrable random element $Y$ of a Hilbert space, the mean of $n$ independent copies has mean squared distance $\frac1n\E\norm{Y-\E Y}^2$ to $\E Y$. Apply this to $\phi$, $g\phi$, $g$ and $\phi\otimes\phi$, the last one in Hilbert--Schmidt norm. All are bounded, so $\E\norm{\Sigma_n-\Sigma}+\E\norm{b_n-b_g}\le\frac C{\sqrt n}$. As $\norm{(\Sigma_n+sI)^{-1}}\le\frac1s$,
\[
\E\norm{w_n-w^\circ}\le\frac Cs\Bigl(1+\frac1s\Bigr)\frac1{\sqrt n}\le\frac C{s\sqrt n}\qquad(s\ge\delta).
\]
As $g$ is centred, intercepts vanish in the scalar product with $g$: $\ip g{Hg}=\ip{b_g}{w_n}$ and $\ip g{H^\circ g}=\ip{b_g}{w^\circ}$. All constants are uniform in the tree. So $|M_i-M_i^\circ|\le\frac C{s\sqrt n}$ for $i\in\{1,2,12\}$, and $|M_1|\le\frac Cs$. With \eqref{eq:Dpop}, $\mathcal D\ge\frac cs-\frac{2C}{s\sqrt n}\ge\frac c{2s}$ for $n\ge n_2$.
\end{proof}

\subsection{Assembly}\label{sec:assembly}

We now return to $K$ trees, penalties $\lambda_t$ with $s_t=\lambda_t/n$, and weights $\pi_t$. Write $M_{1,t}$ and $\mathcal D_t$ for the quantities of tree $t$. Let
\[
h=\Lambda_n^{-1/(1+2\gamma)},\qquad\text{so that}\qquad\frac1{\Lambda_nh}=h^{2\gamma}=\Lambda_n^{-a^*},\qquad\vartheta=1+2\ln2 .
\]
As $n\to\infty$, $h\to0$ and $nh\to\infty$. We take $n\ge\max(n_1,n_2)$ large enough, depending on $d$, that $nh\ge1$, $64h<1$ and $h^\vartheta<\delta$.

\begin{lemma}[Very small penalties]\label{lem:verysmall}
If $nh\ge1$ and $64h<1$, every tree with $s_t\le h^\vartheta$ satisfies $\E\sum_iw_i^t(x)\,\ind{\prod_j|x_j-x_{ij}|\le64h}\ge\frac18$.
\end{lemma}

\begin{proof}
With such a penalty the fit is local at scale $h$: little weight leaves a cell of volume of order $h$. Follow the path of $x$ to the first $l$ with $V_l\le64h$, and call it $l^*\ge1$. Let $m$ be the integer part of $2\ln(1/h)$, so $m\ge8$. The variable $-2\ln V_m$ is a sum of $m$ standard exponential variables. It exceeds $m-1$ if and only if a Poisson variable of mean $m-1$ is at most $m-1$, which has probability at least $\frac12$, because an integer mean is a median of a Poisson law. As $2\ln\frac1{64h}<m+1-2\ln64<m-1$, $\P(l^*\le m)\ge\frac12$. By the lack of memory of $-\ln R$, $\P(V_{l^*}<16h)=\frac1{16}$. So $l^*\le m$ and $V_{l^*}\ge16h$ hold together with probability at least $\frac7{16}\ge\frac14$. This event depends only on the path down to $v_{l^*}$. Given this path and the number $N_{l^*}$ of observations in $v_{l^*}$, $x$ and these observations are independent and uniform in this cell. So by Lemma~\ref{lem:influence} the expected weight outside $v_{l^*}$ is at most $(\lambda_t2^{l^*}+2)/(N_{l^*}+1)$. Given the path alone, $N_{l^*}$ is $\Bin(n,V_{l^*})$. So by \eqref{eq:binom}, on the event above and given the path, the expected weight outside $v_{l^*}$ is at most
\[
\frac{\lambda_t2^{l^*}+2}{nV_{l^*}}\le\frac{h+\frac2n}{16h}\le\frac3{16},
\]
since $s_t2^{l^*}\le h^\vartheta2^{2\ln(1/h)}=h$ and $nh\ge1$. The observations inside $v_{l^*}$ satisfy $\prod_j|x_j-x_{ij}|\le64h$. So the expected weight on them is at least $\frac14\cdot\frac{13}{16}\ge\frac18$.
\end{proof}

\begin{proof}[Proof of Theorem~\ref{thm:main}]
Trees with small penalties pay in noise, the others in contrast, and in each case the price is at least $h^\gamma$ times the signal they keep. Let $\Pi_1$ be the total weight $\pi$ of the trees with $s_t\le h^\vartheta$, $\Pi_2$ that of the trees with $h^\vartheta<s_t<\delta$, and $\Pi_3=\sum_{t:\,s_t\ge\delta}\pi_t/s_t$. Put $\Pi=\Pi_1+\Pi_2+\Pi_3$. We bound three quantities. Constants now depend on $d,\sigma^2,u_1,u_2,v$.

\emph{Signal kept.} Let $\bar M_1=\sum_t\pi_tM_{1,t}$. As $|M_{1,t}|\le1$, and $|M_{1,t}|\le\frac C{s_t}$ if $s_t\ge\delta$, $|\bar M_1|\le C\,\Pi$.

\emph{Contrast.} Let $\bar{\mathcal D}=\sum_t\pi_t\mathcal D_t=\E[G_*(x)\bar Hf(x)]$. By Propositions~\ref{prop:small} and~\ref{prop:large} all $\mathcal D_t$ are positive. If $h^\vartheta<s_t<\delta$, then $\mathcal D_t\ge cs_t^\beta\ge ch^{\vartheta\beta}\ge ch^\gamma$, because $\vartheta\beta\le\gamma$ by Lemma~\ref{lem:roots}. If $s_t\ge\delta$, then $\mathcal D_t\ge\frac c{s_t}$. So $\bar{\mathcal D}\ge c\,(h^\gamma\Pi_2+\Pi_3)$.

\emph{Noise.} By Lemma~\ref{lem:verysmall}, the averaged weights put an expected mass at least $\frac{\Pi_1}8$ on the observations with $\prod_j|x_j-x_{ij}|\le64h$. By Lemma~\ref{lem:noise}, and since $\ln\frac1{64h}\le\ln n$, $\E\sum_i\bar W_i^2\ge\frac{c\,\Pi_1^2}{\Lambda_nh}=c\,h^{2\gamma}\Pi_1^2$.

By \eqref{eq:riskdec} and \eqref{eq:twoproj} with $G_0=G_*$, $\risk$ is at least each of three terms, hence at least a third of their sum. So
\[
\risk\ge c\,\bigl[(1-B\bar M_1)^2+B^2(h^\gamma\Pi_2+\Pi_3)^2+B^2h^{2\gamma}\Pi_1^2\bigr]\ge c\,\bigl[(1-B\bar M_1)^2+B^2h^{2\gamma}\Pi^2\bigr].
\]
Finally $1\le|1-B\bar M_1|+|B||\bar M_1|\le|1-B\bar M_1|+C|B|\Pi$. So $1\le C(1+h^{-\gamma})\sqrt\risk$, and $\risk\ge c_0h^{2\gamma}=c_0\Lambda_n^{-a^*}$.
\end{proof}
\section{An idealised supervised tree: proof of Proposition~\ref{prop:supervised}}\label{app:supervised}

In the middle of the cube the cell of a point extends on both sides, and the mean is nearly right. At a face it extends on one side only, and in the direction across the face the mean is off by half a cell. An affine correction that repairs the faces spoils the middle.

Only axes $1,\dots,s$ are ever cut, since the gain is zero on the others. Let $\bar f=\int f$. Let $w_j$ be the side of the final cell of $x$ on axis $j$ and $z_j$ its centre, so that $g_\kappa(x)-f(x)=\E\sum_j\beta_j(z_j-x_j)$, the expectation being over the tree.

\step{Step 1. Test function.} Let $0<\delta\le\frac12$ and $G=\frac1\delta\ind{x_1\le\delta}-1+6(1-\delta)\xi_1$. Then $\int G=0$ and $\int G\xi_1=\frac{\delta-1}2+\frac{6(1-\delta)}{12}=0$, so $\int Gf=0$. As $G$ is the residual of a projection of $\frac1\delta\ind{x_1\le\delta}$, $\int G^2\le\frac1\delta$. Cells are boxes, so the integral of $G(x_1)(z_j-x_j)$ over a cell is zero for $j\ne1$. In a cell the mean of $\xi_1(z_1-x_1)$ is $-w_1^2/12$. Hence
\[
\int G\,(A+Bg_\kappa-f)=B\beta_1\Bigl(\E[z_1-x_1\mid x_1\le\delta]-\frac{1-\delta}2\,\E w_1^2\Bigr).
\]
Let $x^\circ=(0,x_2,\dots,x_d)$, let $W$ be the side on axis $1$ of its final cell in the same tree, and $e=\E W$. If $x_1<W$, the two points have the same cell and $z_1=\frac W2$. If not, $z_1\ge0$ and $W\le x_1$. In both cases $z_1-x_1\ge\frac W2-\frac{3x_1}2$. Since $W$ is independent of $x_1$, Cauchy--Schwarz gives
\begin{equation}\label{eq:s1}
\int(A+Bg_\kappa-f)^2\ge\delta B^2\beta_1^2\Bigl(\frac e2-\frac{3\delta}4-\frac{\E w_1^2}2\Bigr)_+^2 .
\end{equation}
If $B\le\frac12$, the test function $f-\bar f$ gives another bound. For a fixed partition, cell means are an orthogonal projection, so $0\le\int(f-\bar f)g_\kappa\le\Var f$. Hence $\int(f-\bar f)(A+Bg_\kappa-f)\le-\frac12\Var f$, and the error is at least $\frac14\Var f$.

\step{Step 2. $\E w_j^2\le C\kappa^\theta$ for some $\theta\in(\frac1s,1)$.} Let $\upsilon_j=|\beta_j|w_j$ and $D=\sum_{j\le s}\upsilon_j^2$ along the path of $x$. At a cut let $p_j$ be the proportions. The numbers $\eta_j=|2p_j-1|$, $j\le s$, are independent and uniform on $[0,1]$. The winner $J$ maximises $(1-\eta_j^2)\upsilon_j^2$. The point keeps a fraction $\varsigma$ of the volume, equal to $p$ with probability $p$ and to $1-p$ with probability $1-p$, for $p=p_J$. After the cut $D'=D-(1-\varsigma^2)\upsilon_J^2$. For $0<\theta<1$, given the cut,
\[
\E\varsigma^{-\theta}=p^{1-\theta}+(1-p)^{1-\theta}\le2^\theta,\qquad\E[\varsigma^{-\theta}(1-\varsigma^2)]=p(1-p)\,[\Xi(p)+\Xi(1-p)],
\]
with $\Xi(y)=(1+y)y^{-\theta}$. Since $\Xi''(y)=\theta y^{-\theta-2}[(1+\theta)-(1-\theta)y]>0$ on $(0,1]$, $\Xi$ is convex, and the second quantity is at least $2p(1-p)\Xi(\frac12)=\frac34\,2^\theta(1-\eta_J^2)$. Hence $\E[\varsigma^{-\theta}D']\le2^\theta\bigl(D-\frac34\,\E\max_j(1-\eta_j^2)\upsilon_j^2\bigr)$. The last expectation is a convex and symmetric function of $(\upsilon_j^2)_{j\le s}$. At a given sum it is minimal when all are equal, with value $\frac Ds(1-\E\min_j\eta_j^2)=\frac Ds\bigl(1-\frac2{(s+1)(s+2)}\bigr)$. So $\E[\varsigma^{-\theta}D']\le D$ for
\[
\theta=-\log_2(1-c_s),\qquad c_s=\frac3{4s}\Bigl(1-\frac2{(s+1)(s+2)}\Bigr).
\]
One has $s\theta>1$: $s\theta=2\log_2\frac{16}{11}>1.08$ for $s=2$, $s\theta=3\log_2\frac{40}{31}>1.10$ for $s=3$, and $s\theta\ge\frac{sc_s}{\ln2}\ge\frac{0.7}{\ln2}>1$ for $s\ge4$. Also $\theta<1$. With $V_k$ the volume after $k$ cuts, $V_k^{-\theta}D_k$ is a nonnegative supermartingale. At the final time $\mathcal T$, which is finite by Step 3, $V_{\mathcal T}\le\kappa$, so $\E D_{\mathcal T}\le\kappa^\theta D_0$.

\step{Step 3. $e\ge c\,\kappa^{1/s}$.} Follow $x^\circ$. On axis $1$ it keeps the lower side, a fraction $p_1$, and on the other axes the fraction is as in Step 2. Let $\nu=\frac1{2s}$ and $\mathsf R=\bigl(\prod_{j\le s}\upsilon_j\bigr)^{1/s}/\upsilon_1$. A cut on another axis multiplies $\mathsf R$ by $\varsigma^{1/s}$, so $\varsigma^{-\nu}\mathsf R'\le\mathsf R$. A cut on axis $1$ multiplies it by $p_1^{1/s-1}$, so $\varsigma^{-\nu}\mathsf R'=\mathsf Rp_1^{-1+\nu}$. Let $m$ be an axis with the largest $\upsilon_m$. If $\mathsf R>1$, then $\upsilon_m\ge\mathsf R\upsilon_1$ and $m\ne1$. Axis $1$ can then win only if $1-\eta_m\le1-\eta_m^2\le4p_1\mathsf R^{-2}$, which given $p_1$ has probability at most $\min(1,4p_1\mathsf R^{-2})$. So
\[
\E[\varsigma^{-\nu}\mathsf R'\mid\text{past}]\le\mathsf R+\mathsf R\int_0^1y^{-1+\nu}\min\bigl(1,4y\,\mathsf R^{-2}\bigr)dy\le\mathsf R+C\qquad(\mathsf R>1),
\]
and the bound $\mathsf R+C$ is clear if $\mathsf R\le1$. Similarly $\E[\varsigma^{-\nu}\mid\text{past}]\le C$.

If all $p_j$, $j\le s$, are in $[\frac13,\frac23]$, the volume is multiplied by at most $\frac23$. This has probability $3^{-s}$, and two such cuts divide the volume by more than $2$. So the mean number of $k<\mathcal T$ with $V_k\in(2^i\kappa,2^{i+1}\kappa]$ is at most $2\cdot3^s$, for each $i\ge0$. Hence $\mathcal T<\infty$ and $\E\sum_{k<\mathcal T}V_k^{-\nu}\le C\kappa^{-\nu}$. Summing the two bounds above, with truncation at a fixed time and Fatou's lemma, $\E[V_{\mathcal T}^{-\nu}\mathsf R_{\mathcal T}]+\E V_{\mathcal T}^{-\nu}\le C\kappa^{-\nu}$. As $V_{\mathcal T}\le\kappa$, $\E\mathsf R_{\mathcal T}\le C$. Now $W=b_0V_{\mathcal T}^{2\nu}/\mathsf R_{\mathcal T}$ with $b_0=\bigl(\prod_{j\le s}|\beta_j|\bigr)^{1/s}/|\beta_1|$. By Cauchy--Schwarz and Jensen's inequality,
\[
e=b_0\,\E\frac{V_{\mathcal T}^{2\nu}}{\mathsf R_{\mathcal T}}\ge b_0\frac{(\E V_{\mathcal T}^\nu)^2}{\E\mathsf R_{\mathcal T}}\ge\frac{b_0}{\E\mathsf R_{\mathcal T}\,(\E V_{\mathcal T}^{-\nu})^2}\ge c\,\kappa^{2\nu}=c\,\kappa^{1/s}.
\]

\step{Conclusion.} Take $\delta=\frac e8$. As $\theta>\frac1s$, $\E w_1^2\le\frac e4$ for $\kappa$ small, and the bracket in \eqref{eq:s1} is at least $\frac e4$. If $B\ge\frac12$ the error is at least $\frac{\beta_1^2e^3}{512}\ge c\,\kappa^{3/s}$. If $B\le\frac12$ it is at least $\frac14\Var f$. \qed
\end{document}